\documentclass[journal]{IEEEtran}
\usepackage{amsmath,amssymb,mathtools}
\usepackage{amsthm}
\usepackage{booktabs}
\usepackage{multirow}
\usepackage{graphicx}
\usepackage{cite}
\usepackage{url}
\usepackage[dvipsnames]{xcolor}
\usepackage{array}
\usepackage{algorithm}
\usepackage{graphicx}
\usepackage{subcaption}

\usepackage{algpseudocode}
\makeatletter
\algnewcommand{\LState}[1]{\State\parbox[t]{\dimexpr\linewidth-\ALG@thistlm\relax}{\raggedright\strut#1}}
\makeatother
\usepackage{tikz}
\usetikzlibrary{arrows.meta,positioning,fit,decorations.pathreplacing,shapes.geometric,calc}
\usepackage{fontawesome5}
\usetikzlibrary{arrows.meta,fit,calc,backgrounds}

\newcommand{\method}{SafeLyDreamer}

\newcommand{\R}{\mathbb{R}}
\newcommand{\E}{\mathbb{E}}
\newcommand{\ind}{\mathbf{1}}
\newcommand{\Kset}{\mathcal{K}}

\newcommand{\Mset}{\mathcal{M}}
\DeclareMathOperator{\CVaR}{CVaR}
\DeclareMathOperator{\clip}{clip}

\newtheorem{lemma}{Lemma}

\theoremstyle{definition}
\newtheorem{remark}{Remark}

\usepackage{placeins}
\usepackage{bbm}
\usepackage{balance}
\usepackage{microtype}
\usepackage[colorlinks]{hyperref}
\hypersetup{
    colorlinks = true,
    linkcolor  = red,       
    citecolor  = blue,       
    urlcolor   = blue        
}

\newcommand{\icB}[1]{\textcolor{blue!55!black}{#1}}
\newcommand{\icS}[1]{\textcolor{orange!85!black}{#1}}
\newcommand{\icL}[1]{\textcolor{red!75!black}{#1}}
\newcommand{\icA}[1]{\textcolor{purple!65!black}{#1}}
\newcommand{\icG}[1]{\textcolor{black!65}{#1}}
\usepackage{enumitem}
\usepackage{stfloats}  
\begin{document}
\bstctlcite{IEEEexample:BSTcontrol}

\title{A Lyapunov-Based World Model Approach for Tracking-Aware Sensing-Assisted Vehicular Communication Under Random Traffic}
  \author{\IEEEauthorblockN{Elaheh Ataeebojd,~\IEEEmembership{Member,~IEEE}, Mehdi Monemi,~\IEEEmembership{Member,~IEEE}, and Mehdi Rasti, \IEEEmembership{Senior Member,~IEEE}
 		\thanks{E. Ataeebojd, M. Monemi, and M. Rasti are with the Centre of Wireless Communications, University of Oulu, Oulu, Finland (email: \{elaheh.ataeebojd, mehdi.monemi, mehdi.rasti\}@oulu.fi).}
 		}
   }

\maketitle

\begin{abstract}
Safety-critical vehicular services require sporadic packets to be delivered within strict deadlines. In sensing-assisted vehicular communication, this requires beams steered toward accurately tracked vehicles, whose tracks are refreshed only by the echoes of these beams. Tracking and communication are therefore tightly coupled, and this coupling becomes critical under random traffic and intermittent blockage. We formulate a joint scheduling and resource allocation problem that minimizes the conditional value-at-risk of the tracking errors together with a sensing overhead cost, subject to per-vehicle sensing age of information (AoI), tracking accuracy, and delay--reliability constraints and a total power budget. Since the base station observes the network only partially, we reformulate the problem as a constrained partially observable Markov decision process and propose \method{}, a safe world model approach that propagates per-vehicle Lyapunov virtual queues through imagination, so that the constraint debt of each vehicle becomes part of the imagined state. We show that, for any policy, stable AoI queues imply the sensing AoI constraints, and the reliability queues bound how far the failure fraction of each vehicle exceeds its target in every episode. Simulation results show that \method{} converges faster than SafeDreamer and other learning-based baselines and, with 8 vehicles, violates the constraints in only 1.6\% of the episodes, against 8.3\% for SafeDreamer. Compared with the non-learning baselines, it attains a similar safety level with up to 90\% less sensing overhead and up to 56\% less power.
\end{abstract}


\section{Introduction}
\IEEEPARstart{S}{afety-critical} vehicle-to-everything (V2X) services, such as cooperative collision avoidance and hazard warnings, generate sporadic event-triggered packets~\cite{3gpp22186,3gpp37885} that are delivered over narrow millimeter-wave beams aligned with fast-moving vehicles. In sensing-assisted communication, a key use case of integrated sensing and communication (ISAC), the base station (BS) maintains this alignment without pilot overhead by tracking the vehicles through the echoes of its own beams~\cite{cheng2022vehicular,liu2022isac,liu2020radar}. The track accuracy thus determines whether the packets meet their deadlines. A vehicle without a backlog, however, is tracked only by a dedicated sensing beam, which occupies a radio frequency (RF) chain, consumes power, and interferes with the other beams. In every slot, the BS must therefore decide which vehicles to serve and which to sense, together with the power and beam configuration.

This joint scheduling and resource allocation problem poses three challenges. First, the network state is partially observable, since the BS observes the vehicles only through noisy and intermittent echoes and cannot observe the blockage or traffic states. Second, the decisions are coupled over time, since an unsensed track degrades the future beam alignment and a delayed packet may later expire. Third, safety-critical services impose stringent per-vehicle latency and reliability requirements~\cite{3gpp22186}.

Learning-based decision making suits such problems, since it does not require the network statistics. Most existing approaches, however, are reactive: model-free deep reinforcement learning (DRL) maps current observations to actions and requires extensive interaction with the network~\cite{hieu2022transferable,wang2026beam}. World models are a predictive alternative~\cite{ha2018world,hafner2025dreamerv3}. They learn a latent belief over the hidden network state and its dynamics and train the policy on imagined multi-step trajectories, which addresses the first two challenges. Unlike classical model-based reinforcement learning (RL)~\cite{moerland2023mbrl,janner2019mbpo}, they do not assume full observability, and they have recently been applied to vehicular link scheduling~\cite{wang2025dmwm}.

The third challenge raises a methodological question: how should per-vehicle long-term constraints enter a learned policy? DRL typically adds the constraint costs to the reward as penalties, which do not guarantee constraint satisfaction. Lagrangian relaxation, as in the safe world model SafeDreamer~\cite{huang2024safedreamer}, learns one multiplier per constraint on an aggregate cost, which reacts only after a violation and cannot identify the lagging vehicle. Lyapunov optimization~\cite{neely2010stochastic} turns each constraint into a virtual queue that weights the decision of every vehicle in every slot. It guarantees long-term average constraints, but only if its per-slot drift-plus-penalty problem is solved with the current network state. Moreover, its one-slot decisions ignore the coupling over time. Hence, world models address the first two challenges, and Lyapunov queues capture the per-vehicle constraint debt of the third, but neither addresses all three challenges together.

We therefore propose \method{}, which combines both paradigms by extending DreamerV3~\cite{hafner2025dreamerv3} with per-vehicle Lyapunov virtual queues for the sensing age of information (AoI) and delay--reliability constraints. Its key principle is that the constraint debt of each vehicle becomes part of the imagined state instead of a learned weight on an aggregate cost. The queues are computed from the observed detections and packet outcomes and propagated through imagination, so the policy anticipates the debt of each vehicle over several slots and cannot hide an underserved vehicle behind the others. For any policy, the queues bound how far the average sensing AoI and the failure fraction of each vehicle exceed their targets, and this excess vanishes in the long run if the queues are stable. Since their stability under the learned policy is not guaranteed, the constraint satisfaction is verified empirically. This work contributes in both directions: world models enable per-vehicle reliability in sensing-assisted communication, and this requirement reshapes how a safe world model handles constraints.

\subsection{Related Work}
\emph{Constrained learning-based resource management:} Learning-based ISAC designs have mostly relied on model-free DRL, which has been used to select between the radar and data transmission functions of an autonomous vehicle under environmental uncertainty~\cite{hieu2022transferable}, to allocate the beams of a multi-user ISAC system to reduce the latency arising from queue dynamics and the sensing estimation error~\cite{wang2026beam}, to adapt an ISAC waveform to the queue length and the age of updates~\cite{delamou2025joint}, and to track beams~\cite{he2026dualstage}. In~\cite{zakeri2026drl,zakeri2026aoiml}, DRL decides when to sense, and a reward designed via Lyapunov optimization enforces an average sensing budget. Safe DRL with a teacher that replaces infeasible actions guarantees per-decision constraints~\cite{gunesreyhan2025safe}, but it relies on analytical expressions of the constraints.

\emph{Sensing-assisted beam management in vehicular networks:} The beams have been predicted with extended Kalman filtering~\cite{liu2020radar} and message passing~\cite{yuan2021bayesian}, widened to cover extended vehicles~\cite{du2023extended}, and adapted to curved roads by activating a varying number of antennas under a misalignment-probability constraint~\cite{meng2023roadway}. Learning-based beam predictors~\cite{liu2022predictive,liang2025predictive} and multi-vehicle designs with power allocation~\cite{guo2024predictive,li2025nlos} have also been proposed. These works optimize the beams slot by slot, ignoring the effect of the current decisions on future slots, and model neither the circuit power of the active antennas nor random traffic, packet backlogs, and deadlines.

\emph{Timeliness, queues, and reliability in ISAC:} In~\cite{zhang2026statistical}, the AoI violation probability of the short sensory packets of a single vehicle was bounded via stochastic network calculus to optimize the power split between sensing and communication. A bi-static ISAC system that detects randomly arriving ultra-reliable low-latency messages and prioritizes their delivery was proposed in~\cite{nikbakht2026isac}. Lyapunov optimization has been used to stabilize the data queues during power allocation in vehicular ISAC~\cite{yang2024dynamic}, combined with DRL for resource allocation~\cite{wang2023power} and task offloading~\cite{lysac2024}, applied to meet average communication and sensing requirements in dynamic precoding~\cite{zakeri2025lyapunov} and sensing-assisted beamforming~\cite{zakeri2025multimodal}, and combined with a mixture of experts to improve the tracking accuracy under an energy budget~\cite{fan2026lyapunov}. These designs enforce queue stability or long-term average performance, but they do not target the per-vehicle deadline reliability that safety-critical services require.

\subsection{Contributions}
As Table~\ref{tab:related} shows, several aspects remain open. First, existing works on sensing-assisted communication~\cite{liu2020radar,yuan2021bayesian,du2023extended,meng2023roadway,guo2024predictive} aim to improve the data rate or the tracking accuracy without modeling the packet arrivals, so they cannot ensure that each packet meets its deadline with the required reliability. Second, the works in~\cite{zhang2026statistical,nikbakht2026isac,yang2024dynamic,wang2023power} investigate the timeliness, queues, or reliability of ISAC, but they do not capture the dependence of packet delivery on tracking accuracy, and the analyses in~\cite{zhang2026statistical,nikbakht2026isac} are restricted to a single vehicle. In sensing-assisted communication, however, the beam alignment depends on the tracking accuracy, so communication reliability and sensing accuracy must be ensured jointly for each vehicle. Third, world models have not yet been applied to sensing-assisted communication~\cite{wang2025dmwm}, and no safe world model enforces per-vehicle constraints.

\begin{table}[t!]
\caption{Comparison of the Proposed Approach With Related Work}
\label{tab:related}
\centering
\scriptsize
\setlength{\tabcolsep}{1.2pt}
\renewcommand{\arraystretch}{1.0}
\newcommand{\y}{\checkmark}
\newcommand{\n}{--}
\begin{tabular}{@{}p{2.5em}@{\hspace{1pt}}cccc ccccccc l l@{}}
\toprule
& \multicolumn{4}{c}{System model} & \multicolumn{7}{c}{Constraints} & & \\
\cmidrule(lr){2-5}\cmidrule(lr){6-12}
Ref. & SA & MV & RT & PO & D & R & AoI & TR & DR & SF & P & Objective & Approach\\
\midrule
\cite{liu2020radar}          & \y & \y & \n & \n & \n & \n & \n & \n & \y & \n & \y & PCRB & Optimization\\
\cite{du2023extended}        & \y & \n & \n & \n & \n & \n & \n & \n & \n & \n & \n & Data rate & Optimization\\
\cite{meng2023roadway}       & \y & \n & \n & \n & \n & \n & \n & \y & \n & \n & \n & Array gain & Optimization\\
\cite{guo2024predictive}     & \y & \y & \n & \n & \n & \n & \n & \y & \n & \n & \y & Data rate & Optimization\\
\cite{li2025nlos}            & \y & \y & \n & \n & \n & \n & \n & \n & \n & \n & \y & AoI, CRB & Optimization\\
\cite{zhang2026statistical}  & \n & \n & \y & \n & \n & \n & \n & \n & \n & \n & \y & AVP & Optimization\\
\cite{yang2024dynamic}       & \n & \y & \y & \n & \n & \n & \n & \n & \y & \n & \y & Sensing MI & LO\\
\cite{wang2023power}         & \n & \y & \y & \n & \n & \n & \n & \n & \y & \n & \y & Power & DRL\,+\,LO\\
\cite{lysac2024}             & \n & \y & \y & \n & \n & \n & \n & \n & \n & \n & \y & Delay, energy & DRL\,+\,LO\\
\cite{zakeri2025lyapunov}    & \n & \n & \n & \n & \n & \n & \n & \n & \y & \n & \y & Sensing SNR & LO\\
\cite{zakeri2025multimodal}  & \y & \n & \n & \n & \n & \n & \n & \n & \n & \y & \y & SNR & LO\\
\cite{fan2026lyapunov}       & \y & \y & \n & \n & \n & \n & \n & \n & \n & \n & \y & PCRB & DRL\,+\,LO\\
\cite{wang2026beam}          & \y & \y & \y & \n & \n & \n & \n & \n & \n & \n & \y & Delay, estimation error & DRL\\
\cite{zakeri2026drl}         & \y & \n & \n & \n & \n & \n & \n & \n & \n & \y & \n & SNR & DRL\,+\,LO\\
\cite{zakeri2026aoiml}       & \y & \n & \n & \n & \n & \n & \n & \n & \n & \y & \n & Beam pred.\ loss & DRL\,+\,LO\\
\cite{gunesreyhan2025safe}   & \n & \y & \n & \n & \n & \y & \y & \n & \n & \n & \y & Power & Safe DRL\\
\cite{wang2025dmwm}          & \n & \y & \y & \y & \n & \n & \n & \n & \n & \n & \n & AoI & World model\\
\midrule
\textbf{This work}           & \y & \y & \y & \y & \y & \y & \y & \y & \n & \n & \y & \begin{tabular}[t]{@{}l@{}}Tracking CVaR,\\ sensing overhead\end{tabular} & \method{}\\
\bottomrule
\end{tabular}
\vspace{2pt}
\parbox{\columnwidth}{\scriptsize
SA: sensing-assisted beam management; MV: multiple vehicles; RT: random traffic; PO: partial observability; D: delay; R: reliability; TR: tracking; DR: data rate; SF: sensing frequency; P: power or energy; LO: Lyapunov optimization; MI: mutual information; (P)CRB: (posterior) Cram\'er--Rao bound; AVP: AoI violation probability.}
\end{table}

To address these gaps, we consider a multi-vehicle sensing-assisted network in which the same beams perform tracking and deliver randomly arriving packets within strict deadlines. Since the BS observes the Markovian vehicle states, blockage, and traffic only partially, we formulate the joint scheduling and resource allocation problem as a constrained partially observable Markov decision process (POMDP). Because a large tracking error causes beam misalignment and delays the service of the packets, we minimize the conditional value-at-risk (CVaR) of the tracking errors, i.e., the mean error of the worst-tracked vehicles~\cite{rockafellar2000cvar}, together with a sensing overhead cost that discourages sensing of tracks that are already fresh and accurate. To the best of our knowledge, this is the first work on sensing-assisted communication with random packet arrivals in which the delay reliability of each vehicle depends on its tracking accuracy. The main contributions of this paper are summarized as follows.
\begin{itemize}[leftmargin=*]
    \item We investigate a multi-vehicle sensing-assisted network in which a roadside BS jointly tracks vehicles and serves their randomly arriving packets, where the reliability of packet delivery depends on the tracking accuracy of each vehicle. The model also accounts for intermittent blockage, multi-target interference, finite-blocklength transmission, and the aperture-dependent circuit power of a hybrid array.
    \item The joint scheduling and resource allocation problem is formulated as a constrained POMDP that minimizes the CVaR of the tracking errors together with a sensing overhead cost, subject to per-vehicle delay--reliability, sensing AoI, and tracking accuracy constraints and a total power budget.
    \item We develop \method{}, a safe world model approach that embeds per-vehicle Lyapunov virtual queues for the sensing AoI and the reliability into DreamerV3, while retaining learned multipliers only for the power and tracking constraints. We show that, for any policy, the stability of the AoI queues implies the long-term AoI constraints, derive a finite-sample per-vehicle reliability bound, and add a system queue that carries the reliability debt across episodes.
    \item We evaluate \method{} against SafeDreamer, model-free and model-based DRL baselines, and non-learning baselines. \method{} attains the highest evaluation reward among the learning-based methods within about $1.5\times10^5$ environment steps, whereas SafeDreamer needs about $6\times10^5$. With $8$ vehicles, it violates the constraints in only $1.6\%$ of the episodes, against $8.3\%$ for SafeDreamer. It also needs up to $90\%$ less sensing overhead and up to $56\%$ less power than the non-learning baselines.
\end{itemize}

\subsection{Paper Organization}
The remainder of this paper is organized as follows. Section~\ref{sec:system} presents the system model, and Section~\ref{sec:problem} formulates the joint scheduling and resource allocation problem. Section~\ref{sec:dreamer_solution} presents the \method{} approach, Section~\ref{Results} evaluates its performance, and Section~\ref{Conclusion} concludes the paper.

\emph{Notation:} Boldface lowercase and uppercase letters denote vectors and matrices, respectively. $\R^d$ and $\mathbb C^d$ denote the $d$-dimensional real and complex spaces, and $\mathrm j=\sqrt{-1}$ is the imaginary unit. $(\cdot)^\top$ and $(\cdot)^H$ denote the transpose and the conjugate transpose, $\mathbf I_d$ is the $d\times d$ identity matrix, and $\operatorname{diag}(\mathbf z)$ is the diagonal matrix with the entries of $\mathbf z$ on its diagonal. $[\mathbf Z]_{kl}$ denotes the $(k,l)$th entry of matrix $\mathbf Z$, $|\cdot|$ denotes the absolute value of a scalar or the cardinality of a set, and $\|\cdot\|$ denotes the Euclidean norm. Moreover, $[z]^+=\max\{z,0\}$, $\clip(z,a,b)=[z]_a^b=\min\{\max\{z,a\},b\}$, and $\lfloor\cdot\rfloor$ is the floor function. Finally, $\ind\{\cdot\}$ is the indicator function, $\Pr(\cdot)$ and $\E[\cdot]$ denote probability and expectation, and $\mathcal N(\mathbf m,\mathbf C)$ is the Gaussian distribution with mean $\mathbf m$ and covariance $\mathbf C$.

\begin{figure}[t]
\centering
\noindent\resizebox{0.85\columnwidth}{!}{%
\begin{tikzpicture}[font=\footnotesize,>={Latex[length=1.5mm]}]
  \newcommand{\caricon}[3]{%
    \begin{scope}[shift={(#1,#2)}]
      \draw[fill=#3!30,rounded corners=1.5pt] (-0.3,-0.13) rectangle (0.3,0.13);
      \draw[fill=white,rounded corners=0.8pt] (0.06,-0.1) rectangle (0.17,0.1);
      \draw[fill=white,rounded corners=0.8pt] (-0.24,-0.09) rectangle (-0.16,0.09);
    \end{scope}}
  \fill[gray!14] (-4.5,0.4) rectangle (4.5,1.9);
  \foreach \y in {0.9,1.4} {\draw[white,dashed,line width=0.7pt] (-4.5,\y) -- (4.5,\y);}
  \draw[thick] (-4.5,0.4) -- (4.5,0.4); \draw[thick] (-4.5,1.9) -- (4.5,1.9);
  \node[anchor=west] at (-4.6,2.1) {road segment of length $L_r$ (3 lanes)};
  \coordinate (apex) at (0,-0.74);
  \fill[orange!55,draw=orange!80!black,line width=0.4pt] (apex) -- (-1.55,1.4) -- (-2.0,1.05) -- cycle;  
  \fill[green!30,draw=green!50!black,line width=0.4pt] (apex) -- (-0.35,1.9) -- (1.35,1.9) -- cycle;     
  \fill[green!55,draw=green!50!black,line width=0.4pt] (apex) -- (2.45,0.85) -- (2.75,0.5) -- cycle;     
  \draw[->,orange!75!black,densely dashed,line width=1pt] (-1.55,1.0) .. controls (-0.75,0.55) .. (-0.12,-0.62);
  \draw[->,orange!75!black,densely dashed,line width=1pt] (2.3,0.86) .. controls (1.3,0.55) .. (0.14,-0.6);
  \node[orange!75!black,anchor=east] at (-0.3,0.82) {echo};
  \draw[red!75!black,densely dashed,thick] (apex) -- (-3.35,1.12);
  \node[red!75!black,font=\large] at (-2.42,0.62) {$\times$};
  \node[red!75!black,anchor=north] at (-3.05,0.36) {blocked};
  \foreach \s/\o in {1.0/0.12, 0.75/0.15, 0.5/0.2} {
    \fill[purple,opacity=\o] (-1.8,1.15) ellipse ({0.45*\s} and {0.18*\s});
    \fill[purple,opacity=\o] (3.85,1.65) ellipse ({0.7*\s} and {0.26*\s});
  }
  \node[purple!70!black,anchor=south] at (3.85,1.92) {track uncertainty};
  \caricon{-3.6}{1.15}{blue}  \node[anchor=east] at (-3.92,1.15) {$1$};
  \caricon{-1.8}{1.15}{blue}  \node[anchor=east] at (-2.25,1.15) {$2$};
  \caricon{0.75}{1.65}{blue}  \node[anchor=east] at (0.43,1.65) {$3$};
  \caricon{2.65}{0.65}{blue}  \node[anchor=west] at (2.97,0.65) {$4$};
  \caricon{3.85}{1.65}{blue}  \node[anchor=east] at (3.12,1.65) {$K$};
  \node[orange!75!black,anchor=east] at (-1.0,1.66) {sensing beam};
  \node[green!35!black,anchor=west] at (1.25,1.15) {communication beams};
  \node[green!35!black,anchor=south west] at (0.33,1.92) {small aperture};
  \node[green!35!black,anchor=north west] at (2.1,0.36) {large aperture};
  \draw[dotted] (apex) -- (0,1.9);
  \draw[->] (0,-0.2) arc (90:64:0.55); \node at (0.36,-0.06) {$\theta_i$};
  \fill[gray!35] (-0.62,-1.02) rectangle (0.62,-0.9);
  \draw (-0.62,-1.02) rectangle (0.62,-0.9);
  \foreach \k in {-0.525,-0.375,-0.225,-0.075,0.075,0.225,0.375,0.525} {
    \draw[thick] (\k,-0.9) -- (\k,-0.82);
    \draw[thick,fill=white] (\k-0.05,-0.74) -- (\k,-0.82) -- (\k+0.05,-0.74) -- cycle;}
  \node[anchor=west] at (0.7,-0.95) {ULA, $N$ elements};
  \draw[thick,gray!70!black] (-0.07,-1.02) -- (-0.2,-1.6) (0.07,-1.02) -- (0.2,-1.6);
  \foreach \ya/\yb in {-1.02/-1.31,-1.31/-1.6} {
    \pgfmathsetmacro{\xa}{0.07+0.13*(-1.02-\ya)/0.58}
    \pgfmathsetmacro{\xb}{0.07+0.13*(-1.02-\yb)/0.58}
    \draw[gray!70!black] (-\xa,\ya) -- (\xb,\yb) (\xa,\ya) -- (-\xb,\yb) (-\xb,\yb) -- (\xb,\yb);}
  \draw[thick] (-0.34,-1.6) -- (0.34,-1.6);
  \foreach \x in {-0.3,-0.18,...,0.26} {\draw[gray] (\x,-1.6) -- (\x-0.07,-1.68);}
  \node[anchor=west] at (0.25,-1.3) {BS};
  \foreach \y/\lab/\np/\ty/\tx in {-0.85/1/3/-1.2/-0.15, -1.2/2/1/-1.3/-0.18, -1.7/K/2/-1.45/-0.2} {
    \draw (-2.9,\y-0.14) -- (-1.3,\y-0.14) -- (-1.3,\y+0.14) -- (-2.9,\y+0.14);
    \foreach \s in {1,...,4} {\draw[gray!50] (-1.3-0.32*\s,\y-0.14) -- (-1.3-0.32*\s,\y+0.14);}
    \foreach \s in {1,...,\np} {\fill[blue!45] (-1.3-0.32*\s+0.04,\y-0.1) rectangle (-1.3-0.32*\s+0.28,\y+0.1);}
    \draw[->] (-3.4,\y) -- (-2.95,\y);
    \node[anchor=east] at (-3.42,\y) {$Q_{\lab}$};
    \draw[->] (-1.25,\y) -- (\tx,\ty);
  }
  \node[font=\scriptsize] at (-3.7,-1.43) {$\vdots$};
  \node[anchor=south] at (-3.15,-0.73) {random arrivals};
  \node[anchor=north] at (-2.1,-1.88) {per-vehicle FIFO queues, deadline $D$};
\end{tikzpicture}%
}
\caption{Sensing-assisted vehicular network, in which a roadside BS tracks $K$ vehicles and serves their downlink packet queues.}
\label{fig:system}
\end{figure}
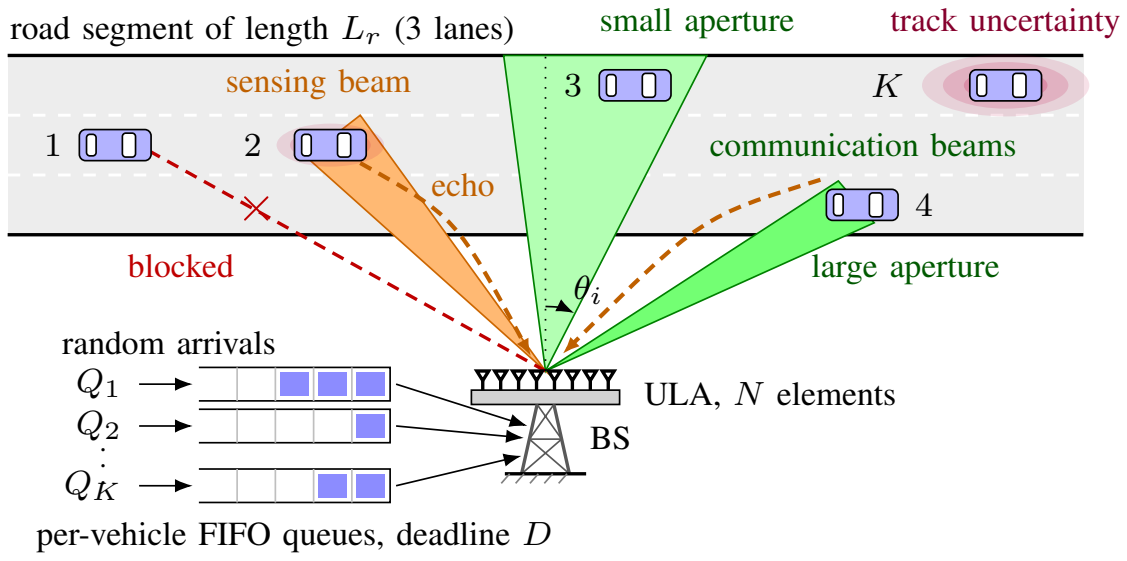

\section{System Model}\label{sec:system}
\subsection{Network Model}
As shown in Fig.~\ref{fig:system}, we consider a sensing-assisted vehicular network in which a roadside BS simultaneously tracks and serves $K$ vehicles, indexed by $i\in\Kset=\{1,\dots,K\}$, that move along a straight three-lane road segment of length $L_r$. Time is divided into slots $t\in\mathcal T=\{1,\dots,T\}$ of duration $\Delta t$. At the beginning of slot $t$, the BS decides which vehicles to sense and serve and configures its beams based on the information available up to slot $t-1$; the echoes and acknowledgments received in slot $t$ are used from slot $t+1$ onward.

The BS, located at the origin of a Cartesian frame whose $x$-axis is aligned with the road, is equipped with $N_b$ RF chains and a uniform linear array (ULA) of $N$ half-wavelength-spaced antenna elements parallel to the road. It operates as a monostatic full-duplex ISAC transceiver in the millimeter-wave band with carrier frequency $f_c$, wavelength $\lambda=c/f_c$, and bandwidth $B$, where $c$ is the speed of light. Sensing and communication share the waveform, spectrum, and array, and we assume narrowband operation and far-field propagation.

\subsubsection{Mobility Model}
In slot $t$, vehicle $i$ has position $\mathbf x_{i,t}\in\R^2$ and velocity $\mathbf v_{i,t}\in\R^2$, which evolve as
\begin{equation}
  \mathbf v_{i,t+1}=\Pi_{\mathcal V}\big(\mathbf v_{i,t}+\boldsymbol\varsigma_{i,t}\Delta t\big),\:
  \mathbf x_{i,t+1}=\mathbf x_{i,t}+\mathbf v_{i,t+1}\Delta t,
  \label{eq:mobility}
\end{equation}
where $\boldsymbol\varsigma_{i,t}\sim\mathcal N(\mathbf 0,\sigma_a^2\mathbf I_2)$ is a random acceleration, independent across vehicles and slots, and $\Pi_{\mathcal V}(\cdot)$ is the Euclidean projection onto a closed convex set $\mathcal V\subset\R^2$ of admissible velocities, which captures, e.g., speed limits and the road geometry. As in~\cite{liu2020radar}, we describe each vehicle relative to the BS by its range $r_{i,t}=\|\mathbf x_{i,t}\|$ and angle $\theta_{i,t}$, measured from the array broadside, i.e., from the normal to the road, so that $\mathbf x_{i,t}=r_{i,t}\,\mathbf k(\theta_{i,t})$ with the unit vector $\mathbf k(\theta)=[\sin\theta,\cos\theta]^\top$. The radial velocity of the vehicle is then $v^r_{i,t}=\mathbf k(\theta_{i,t})^\top\mathbf v_{i,t}$.

\subsubsection{Blockage Model}
The propagation path between the BS and a vehicle may be intermittently obstructed, e.g., by other vehicles~\cite{3gpp37885,tunc2021mitigating} or roadside objects, or attenuated by weather~\cite{itur838}. To capture these effects without assuming a specific cause, we model the blockage state of link $i$ by a two-state Markov chain $b_{i,t}\in\{0,1\}$~\cite{gilbert1960capacity,gapeyenko2017temporal}, where $b_{i,t}=1$ indicates that the link is blocked. The chains of different vehicles are independent and have the transition probabilities
\begin{equation}
 \Pr(b_{i,t+1}\!=\!1\mid b_{i,t}\!=\!0)=q_b,\;\; \Pr(b_{i,t+1}\!=\!0\mid b_{i,t}\!=\!1)=q_r.
 \label{eq:blockage}
\end{equation}
In steady state, a link is blocked a fraction $q_b/(q_b+q_r)$ of the time, and a blockage lasts $1/q_r$ slots on average. A blocked link suffers a one-way power attenuation $\kappa_b\in(0,1)$, which we capture by the blockage factor $\beta_{i,t}=\kappa_b^{\,b_{i,t}}$. The downlink signal is attenuated by $\beta_{i,t}$, whereas the sensing echo, which traverses the blocked path twice, is attenuated by $\beta_{i,t}^2$.

\subsubsection{Signal Model}
The BS employs a hybrid analog--digital architecture~\cite{mendezrial2016hybrid}, in which each RF chain forms one analog beam by driving a contiguous, possibly overlapping subarray through its phase shifters, and the digital baseband scales each stream by its power, without suppressing interference.

In each slot $t$, the BS enables sensing and communication separately for each vehicle through the binary indicators $m^{\mathrm s}_{i,t},m^{\mathrm c}_{i,t}\in\{0,1\}$, which form the operating mode $m_{i,t}=m^{\mathrm s}_{i,t}+2m^{\mathrm c}_{i,t}\in\{0,1,2,3\}$, i.e., idle, sensing-only, communication-only, and joint sensing--communication, respectively. Since each vehicle is assigned at most one beam, the active beams are indexed by $\Mset_t=\{i\in\Kset:m_{i,t}\neq0\}$, and at most $N_b$ beams can be active (Section~\ref{sec:constraints}). Beam $i$ uses a subarray of $N_{i,t}\in\{1,\dots,N\}$ elements, referred to as its effective aperture, is steered toward the spatial frequency $u_{i,t}\in[-1,1]$, i.e., toward the angle $\arcsin u_{i,t}$, and is transmitted with power $p_{i,t}$.

Let $\mathbf a_\nu(\theta)=[e^{\mathrm j\pi(k-\frac{\nu-1}{2})\sin\theta}]_{k=0}^{\nu-1}$ denote the response of $\nu$ adjacent elements toward angle $\theta$. The analog beamformer $\mathbf f_{i,t}\in\mathbb C^{N}$ is obtained by zero-padding $\mathbf a_{N_{i,t}}(\arcsin u_{i,t})/\sqrt{N_{i,t}}$ to the $N$ elements, so its nonzero entries have constant modulus; in the far field, the position of the subarray within the array affects only the phase of the beam, not its gain. In each channel use, the BS transmits
\begin{equation}
 \mathbf w_t=\sum_{i\in\Mset_t}\sqrt{p_{i,t}}\,\mathbf f_{i,t}\,s_{i,t},
 \label{eq:txsignal}
\end{equation}
where $s_{i,t}$ is a unit-power symbol that carries the downlink data of vehicle $i$ if $m^{\mathrm c}_{i,t}=1$ and is a known probing symbol if the beam is sensing-only. The power gain of beam $i$ toward angle $\theta$ is $G_{N_{i,t}}(\theta,u_{i,t})$, where
\begin{equation}
 G_{\nu}(\theta,u)=1/\nu \times\left|\mathbf a_\nu^{H}(\theta)\,\mathbf a_\nu(\arcsin u)\right|^2.
 \label{eq:arraygain}
\end{equation}
For aperture $\nu$, the gain attains its maximum $\nu$ at $\sin\theta=u$, its main lobe extends over $|u-\sin\theta|<2/\nu$, and its half-power beamwidth is about $1.8/\nu$. The aperture thus sets the trade-off between angular coverage and beamforming gain. A small aperture produces a wide beam that can illuminate a vehicle with an uncertain position, whereas a large aperture produces a narrow, high-gain beam that needs an accurate direction estimate and more phase shifters, which increases the circuit power (Section~\ref{sec:constraints}). Since the best aperture depends on the tracking accuracy, $N_{i,t}$ is selected jointly with $m_{i,t}$, $u_{i,t}$, and $p_{i,t}$.

\subsection{Sensing Model}
Since all transmitted symbols are known at the BS, the echo of every active beam, including a communication-enabled one, can be processed coherently for sensing. A sensing-only or joint beam receives the full coherent processing gain, whereas a communication-only beam provides only a weaker opportunistic echo, which is captured by the sensing weight $\eta^{\mathrm{sen}}_{j,t}=1$ if $m^{\mathrm s}_{j,t}=1$ and $\eta^{\mathrm{sen}}_{j,t}=\eta_{\mathrm{opp}}\in(0,1)$ if $m_{j,t}=2$. Since a vehicle is also illuminated by the main lobes and sidelobes of all other active beams, the effective isotropic radiated power (EIRP) that reaches vehicle $i$ and is usable for sensing, including the blockage attenuation, is
\begin{equation} p^{\mathrm{EIRP}}_{i,t}=\beta_{i,t}\sum_{j\in\Mset_t}\eta^{\mathrm{sen}}_{j,t}\,p_{j,t}\,G_{N_{j,t}}(\theta_{i,t},u_{j,t}).
 \label{eq:illumination}
\end{equation}
The echo is integrated coherently over a coherent processing interval (CPI) of duration $T_{\mathrm{cpi}}\le\Delta t$, and its received power follows the radar equation
\begin{equation}
 p^{\mathrm{echo}}_{i,t}=
 (4\pi)^{-3}\,r_{i,t}^{-4}\,(L_s)^{-1} \, \beta_{i,t}\,p^{\mathrm{EIRP}}_{i,t}\,\bar N_{i,t}\,\lambda^2\,\sigma_{\mathrm{RCS}}\,G_p,
 \label{eq:echo}
\end{equation}
where $\sigma_{\mathrm{RCS}}$ is the radar cross section (RCS) of a vehicle, $G_p\le BT_{\mathrm{cpi}}$ the processing gain of the coherent integration, $L_s$ the system loss, and the factor $\beta_{i,t}$ accounts for the blockage on the return path. Since each echo is received by the subarray that transmitted it, the receive gain $\bar N_{i,t}$ is the power-weighted average aperture of the beams that illuminate vehicle $i$, or $\bar N_{i,t}=1$ if there are none, i.e.,
\begin{equation}
 \bar N_{i,t}=\frac{\beta_{i,t}}{p^{\mathrm{EIRP}}_{i,t}}\sum_{j\in\Mset_t}\eta^{\mathrm{sen}}_{j,t}\,p_{j,t}\,G_{N_{j,t}}(\theta_{i,t},u_{j,t})\,N_{j,t}.
 \label{eq:rxgain}
\end{equation}

\subsubsection{Sensing SINR}
The ability of the BS to separate the echoes of different vehicles is limited by its range resolution $\Delta_r=c/(2B)$, its angular resolution $\Delta_{\theta,i,t}=2/\bar N_{i,t}$, i.e., the Rayleigh resolution of the receive aperture in spatial frequency, which we use as an approximation of the angular resolution in radians, and its Doppler resolution $\Delta_v=\lambda/(2T_{\mathrm{cpi}})$. We collect these resolutions in $\boldsymbol\Delta_{i,t}=[\Delta_r,\Delta_{\theta,i,t},\Delta_v]^\top$. We approximate the leakage of the echo of vehicle $j\neq i$ into the resolution cell of vehicle $i$ by the factor
\begin{equation}
 \Lambda_{ij,t}=\exp\!\Big[-\tfrac12\big(\bar r_{ij,t}^2+\bar\theta_{ij,t}^2+\bar v_{ij,t}^2\big)\Big],
 \label{eq:leakage}
\end{equation}
where $\bar r_{ij,t}=(r_{i,t}-r_{j,t})/\Delta_r$, $\bar\theta_{ij,t}=(\theta_{i,t}-\theta_{j,t})/\Delta_{\theta,i,t}$, and $\bar v_{ij,t}=(v^r_{i,t}-v^r_{j,t})/\Delta_v$ are the separations of the two vehicles in range, angle, and Doppler, measured in resolution cells; the factor approaches one for vehicles that are unresolved in all three dimensions and decays rapidly as they separate in any of them. The sensing signal-to-interference-plus-noise ratio (SINR) of vehicle $i$ is then
\begin{equation}
 \gamma^{\mathrm{sen}}_{i,t}=\frac{p^{\mathrm{echo}}_{i,t}}
 {\underbrace{\sigma_n^2}_{\text{noise}}+\underbrace{\chi_c\,\sigma_n^2}_{\text{clutter}}+\underbrace{p_{\mathrm{SI}}}_{\text{self-interference}}+\underbrace{\textstyle\sum_{j\neq i}\Lambda_{ij,t}\,p^{\mathrm{echo}}_{j,t}}_{\text{multi-target interference}}},
 \label{eq:sensingsinr}
\end{equation}
where $\sigma_n^2=k_BT_0Bn_F$ is the thermal noise power with Boltzmann constant $k_B$, reference temperature $T_0$, and receiver noise figure $n_F$; $\chi_c$ is the clutter-to-noise ratio; and $p_{\mathrm{SI}}=\eta_{\mathrm{PA}}p^{\mathrm{tot}}_{\max}/\varrho_{\mathrm{SI}}$ is the residual self-interference of the full-duplex transceiver after a cancellation of $\varrho_{\mathrm{SI}}$, evaluated conservatively at the largest radiated power that the total power budget $p^{\mathrm{tot}}_{\max}$ allows, where $\eta_{\mathrm{PA}}$ is the power-amplifier efficiency.

\subsubsection{Target Detection and Tracking}\label{sec:tracking}
Vehicle $i$ is detected in slot $t$ if its sensing SINR reaches the detection threshold $\gamma_{\mathrm{th}}$, i.e., $\delta_{i,t}=\ind\{\gamma^{\mathrm{sen}}_{i,t}\ge\gamma_{\mathrm{th}}\}=1$. A detection may also result from a beam assigned to another vehicle or from a sidelobe, and a successful packet delivery neither implies nor requires a detection. A detection provides the measurement
\begin{equation}
 \mathbf y_{i,t}=\big[\tilde r_{i,t},\,\tilde\theta_{i,t},\,\tilde v^r_{i,t}\big]^\top=\big[r_{i,t},\,\theta_{i,t},\,v^r_{i,t}\big]^\top+\mathbf n_{i,t},
 \label{eq:measurement}
\end{equation}
where $\mathbf n_{i,t}\sim\mathcal N\big(\mathbf 0,\operatorname{diag}(\boldsymbol\sigma_{i,t})^2\big)$ is the measurement noise. Its standard deviations in range, angle, and radial velocity, $\boldsymbol\sigma_{i,t}=[\sigma_{r,i,t},\sigma_{\theta,i,t},\sigma_{v,i,t}]^\top$, decrease with the SINR as
\begin{equation}
 \boldsymbol\sigma_{i,t}=\max\Big\{\underline{\boldsymbol\sigma},\;\boldsymbol\Delta_{i,t}\big/\sqrt{2\gamma^{\mathrm{sen}}_{i,t}}\Big\},
 \label{eq:measstd}
\end{equation}
where the maximum is taken element-wise and $\underline{\boldsymbol\sigma}$ is a hardware accuracy floor. We assume perfect data association, i.e., each detection updates the track of the vehicle that produced it.

The BS fuses the intermittent measurements of each vehicle into a Gaussian belief $\mathcal N(\widehat{\boldsymbol\xi}_{i,t},\boldsymbol\Sigma_{i,t})$ over its state vector $\boldsymbol\xi_{i,t}=[\mathbf x_{i,t}^\top,\mathbf v_{i,t}^\top]^\top$ using an extended Kalman filter (EKF)~\cite{barshalom2001estimation}, where the first two diagonal entries of $\boldsymbol\Sigma_{i,t}\in\R^{4\times4}$ are the position variances. Since the BS does not know $\mathcal V$ in \eqref{eq:mobility}, the EKF uses a constant-velocity model with the transition matrix $\boldsymbol\Omega\!\!=\!\!\begin{bsmallmatrix}\mathbf I_2&\Delta t\mathbf I_2\\ \mathbf 0&\mathbf I_2\end{bsmallmatrix}$ and the noise gain $\boldsymbol\Gamma\!\!=\!\!\begin{bsmallmatrix}\frac{\Delta t^2}{2}\mathbf I_2\\ \Delta t\mathbf I_2\end{bsmallmatrix}$. At the beginning of slot $t$, the belief is propagated to $\widehat{\boldsymbol\xi}^-_{i,t}\!\!=\!\!\boldsymbol\Omega\widehat{\boldsymbol\xi}_{i,t-1}$ and $\boldsymbol\Sigma^-_{i,t}=\boldsymbol\Omega\boldsymbol\Sigma_{i,t-1}\boldsymbol\Omega^\top+\sigma_a^2\boldsymbol\Gamma\boldsymbol\Gamma^\top$, where the superscript $-$ marks a prediction, and the beams of slot $t$ are configured from it.

If $\delta_{i,t}=0$, no measurement arrives and the predicted belief is kept, i.e., $\widehat{\boldsymbol\xi}_{i,t}=\widehat{\boldsymbol\xi}^-_{i,t}$ and $\boldsymbol\Sigma_{i,t}=\boldsymbol\Sigma^-_{i,t}$. If $\delta_{i,t}=1$, the measured range and angle are converted to a Cartesian position, and the measured radial velocity is linear in $\mathbf v_{i,t}$ for a given angle, which yields the measurement model
\begin{equation}
 \tilde{\mathbf y}_{i,t}=\begin{bmatrix}\tilde r_{i,t}\,\mathbf k(\tilde\theta_{i,t})\\ \tilde v^r_{i,t}\end{bmatrix}=\mathbf H_{i,t}\boldsymbol\xi_{i,t}+\tilde{\mathbf n}_{i,t},
 \label{eq:convmeas}
\end{equation}
with $\mathbf H_{i,t}=\begin{bsmallmatrix}\mathbf I_2&\mathbf 0\\ \mathbf 0^\top&\mathbf k(\tilde\theta_{i,t})^\top\end{bsmallmatrix}$, where the covariance $\mathbf R_{i,t}$ of $\tilde{\mathbf n}_{i,t}$ follows from $\boldsymbol\sigma_{i,t}$ by linearizing the conversion around the measurement~\cite{barshalom2001estimation}. With the innovation $\boldsymbol\upsilon_{i,t}=\tilde{\mathbf y}_{i,t}-\mathbf H_{i,t}\widehat{\boldsymbol\xi}^-_{i,t}$, its covariance $\mathbf S_{i,t}=\mathbf H_{i,t}\boldsymbol\Sigma^-_{i,t}\mathbf H_{i,t}^\top+\mathbf R_{i,t}$, and the Kalman gain $\mathbf K_{i,t}=\boldsymbol\Sigma^-_{i,t}\mathbf H_{i,t}^\top\mathbf S_{i,t}^{-1}$, the belief is corrected as $\widehat{\boldsymbol\xi}_{i,t}=\widehat{\boldsymbol\xi}^-_{i,t}+\mathbf K_{i,t}\boldsymbol\upsilon_{i,t}$ and $\boldsymbol\Sigma_{i,t}=(\mathbf I_4-\mathbf K_{i,t}\mathbf H_{i,t})\boldsymbol\Sigma^-_{i,t}$. A vehicle that has never been detected starts from an uninformative prior that spans the road segment. Since the process noise $\sigma_a^2\boldsymbol\Gamma\boldsymbol\Gamma^\top$ is added in every slot, whereas a correction occurs only when $\delta_{i,t}=1$, the covariance of an unsensed vehicle grows without bound. This widens the beam that the BS must use to reach the vehicle and, by \eqref{eq:arraygain}, reduces its beamforming gain.

The consistency of each track is monitored through the normalized innovation squared $\mathrm{NIS}_{i,t}=\boldsymbol\upsilon_{i,t}^\top\mathbf S_{i,t}^{-1}\boldsymbol\upsilon_{i,t}$, which, for a consistent filter, follows a chi-squared distribution with three degrees of freedom and thus has mean three~\cite{barshalom2001estimation}. Its exponential moving average
\begin{equation}
 \overline{\mathrm{NIS}}_{i,t}=\kappa_{\mathrm{NIS}}\,\overline{\mathrm{NIS}}_{i,t-1}+(1-\kappa_{\mathrm{NIS}})\,\mathrm{NIS}_{i,t},
 \label{eq:nis}
\end{equation}
is updated in every slot with $\delta_{i,t}=1$, with forgetting factor $\kappa_{\mathrm{NIS}}\in(0,1)$. A value persistently above three indicates that $\boldsymbol\Sigma_{i,t}$ underestimates the actual error, which Section~\ref{sec:wm} uses to inflate the observable tracking risk.

\subsection{Communication Model}

\subsubsection{Downlink Channel and Achievable Data Rate}
The BS serves the vehicles in the downlink through its communication-enabled beams, i.e., the beams with $m^{\mathrm c}_{i,t}=1$. The channel between the BS and vehicle $i$ is dominated by the line-of-sight (LoS) path and is given by
\begin{equation}
 \mathbf h_{i,t}=\sqrt{g_{i,t}}\,e^{\mathrm j\varphi_{i,t}}\,\mathbf a_{N}(\theta_{i,t}), \:
 g_{i,t}=\beta_{i,t}\Big(\frac{\lambda}{4\pi}\Big)^2\frac{G_{\mathrm{rx}}}{r_{i,t}^{\varpi}\,L_s},
 \label{eq:channel}
\end{equation}
where $g_{i,t}$ is the large-scale power gain, $\varphi_{i,t}$ a random phase, $\varpi$ the path-loss exponent, and $G_{\mathrm{rx}}$ the receive antenna gain of the vehicle. Since $\mathbf h_{i,t}$ is determined by its range and angle, the BS obtains its estimate $\hat{\mathbf h}_{i,t}$ from the predicted belief, i.e., from $\hat r^-_{i,t}$ and $\hat\theta^-_{i,t}$, without downlink pilots~\cite{liu2020radar}. The beams are steered by these estimates, and the beamforming gain that vehicle $i$ obtains from its beam is $|\mathbf h_{i,t}^H\mathbf f_{i,t}|^2/g_{i,t}=G_{N_{i,t}}(\theta_{i,t},u_{i,t})$, which, by \eqref{eq:arraygain}, is maximal only if $u_{i,t}=\sin\theta_{i,t}$, with a misalignment loss that grows with the aperture.

All communication-enabled beams share the bandwidth $B$ through space-division multiple access, and every active beam, including the sensing-only beams, leaks power toward the scheduled vehicles. Treating this inter-beam interference as noise, the SINR of vehicle $i$ with $m^{\mathrm c}_{i,t}=1$ under the transmitted signal \eqref{eq:txsignal} is
\begin{equation}
 \gamma^{\mathrm{com}}_{i,t}=\frac{p_{i,t}\,G_{N_{i,t}}(\theta_{i,t},u_{i,t})\,g_{i,t}}
 {\sigma_n^2+\sum_{j\in\Mset_t\setminus\{i\}}p_{j,t}\,G_{N_{j,t}}(\theta_{i,t},u_{j,t})\,g_{i,t}}.
 \label{eq:comsinr}
\end{equation}

Since the packets are short, the Shannon capacity overestimates the achievable data rate. The BS transmits the data in codewords of $M$ channel uses, each of which must be decoded with the target error probability $\epsilon$. By the normal approximation~\cite{polyanskiy2010finite}, the highest data rate of vehicle $i$ in slot $t$ that meets this target is
\begin{equation}
 R_{i,t}=B\bigg[\log_2\!(1+\gamma^{\mathrm{com}}_{i,t})-\sqrt{\frac{V_{i,t}}{M}}\,Q^{-1}(\epsilon)\bigg]^+,
 \label{eq:fbl}
\end{equation}
where $V_{i,t}=\big(1-(1+\gamma^{\mathrm{com}}_{i,t})^{-2}\big)(\log_2 e)^2$ is the channel dispersion and $Q^{-1}(\cdot)$ is the inverse of the Gaussian Q-function $Q(x)=\frac{1}{\sqrt{2\pi}}\int_x^\infty e^{-z^2/2}\,dz$.

\subsubsection{Packet Arrivals, Queueing, and Latency}
Downlink packets of $L$ bits for vehicle $i$ are generated by an independent two-state (ON/OFF) Markov-modulated Bernoulli source, which switches from OFF to ON with probability $q_{\mathrm{on}}$ and from ON to OFF with probability $q_{\mathrm{off}}$. In each slot, a packet arrives, i.e., $\zeta_{i,t}=1$, with probability $\zeta_{\mathrm{on}}$ in the ON state and $\zeta_{\mathrm{off}}$ in the OFF state, and $\zeta_{i,t}=0$ otherwise. The resulting bursty traffic has mean arrival rate $\bar\zeta=\pi_{\mathrm{on}}\zeta_{\mathrm{on}}+(1-\pi_{\mathrm{on}})\zeta_{\mathrm{off}}$, where $\pi_{\mathrm{on}}=q_{\mathrm{on}}/(q_{\mathrm{on}}+q_{\mathrm{off}})$ is the stationary probability of the ON state. The BS buffers the packets of each vehicle in a first-in first-out (FIFO) queue, whose length at the beginning of slot $t$ is $Q_{i,t}$. A packet that arrives during slot $t$ joins the queue at the beginning of slot $t+1$, from which it can be transmitted.

In slot $t$, a communication-enabled beam carries $R_{i,t}\Delta t$ bits and thus delivers up to
\begin{equation}
 \mu_{i,t}=m^{\mathrm c}_{i,t}\big\lfloor R_{i,t}\Delta t/L\big\rfloor
 \label{eq:service}
\end{equation}
packets to vehicle $i$ in FIFO order, each occupying $L/(R_{i,t}\Delta t)$ slots. Each packet is decoded successfully with probability $1-\epsilon$, where the packet error probability is approximated by the codeword error probability. The vehicle acknowledges every packet over an error-free control channel with negligible delay, and after a decoding error, the packet remains at the head of the queue and is retransmitted. Since $R_{i,t}\Delta t\gg L$ whenever the beam is aligned, a scheduled vehicle can clear its whole backlog within one slot, so the packet service is limited by the beam alignment rather than by the data rate. Hence, the finite-blocklength rate determines the minimum SINR required for packet delivery, which is considerably higher than that implied by the Shannon capacity, and thereby couples the delivery outcome to the beam alignment. A packet that can no longer be delivered within $D$ slots of joining the queue expires and leaves it. Let $c_{i,t}$ denote the number of packets of vehicle $i$ that are resolved, i.e., delivered or expired, in slot $t$, and $f_{i,t}\le c_{i,t}$ the number of failures among them. The queue length, with $Q_{i,1}=0$, evolves as
\begin{equation}
 Q_{i,t+1}=Q_{i,t}+\zeta_{i,t}-c_{i,t},\qquad c_{i,t}-f_{i,t}\le\mu_{i,t}.
 \label{eq:queue}
\end{equation}

Consider a packet of vehicle $i$ that joins the queue at the beginning of slot $t_0$, behind $Q_{i,t_0}-1$ other packets. Under FIFO service, it leaves the queue in slot
\begin{equation}
 t_1=\min\Big\{t\ge t_0:\textstyle\sum_{\tau=t_0}^{t}c_{i,\tau}\ge Q_{i,t_0}\Big\}.
 \label{eq:departure}
\end{equation}
If it is the $k$th packet delivered in slot $t_1$, $k\le\mu_{i,t_1}$, its latency in slots, i.e., its queueing delay plus its transmission time, measured from the beginning of slot $t_0$, is
\begin{equation}
 \ell_i=(t_1-t_0)+\frac{k\,L}{R_{i,t_1}\Delta t},
 \label{eq:latency}
\end{equation}
and $\ell_i=\infty$ if it fails. Thus, each packet either is delivered on time with $\ell_i\le D$ or fails, which includes deadline expiration and non-delivery by the end of the horizon. $F_{i,t}=\sum_{\tau\le t}f_{i,\tau}$ and $C_{i,t}=\sum_{\tau\le t}c_{i,\tau}$ denote the cumulative numbers of failed and resolved packets of vehicle $i$ up to slot $t$.

\begin{remark}[\textbf{Sensing--communication coupling}]\label{rem:coupling}
Sensing and communication are coupled in three ways. Since the beams are steered toward the predicted belief, the tracking accuracy determines the beam alignment $G_{N_{i,t}}(\theta_{i,t},u_{i,t})$ in \eqref{eq:comsinr} and, hence, the service rate and latency in \eqref{eq:fbl}--\eqref{eq:latency}. Every communication-enabled beam produces an opportunistic echo in \eqref{eq:illumination} that can refresh the tracks, and all beams share the RF chains and the power budget and interfere in \eqref{eq:sensingsinr} and \eqref{eq:comsinr}. 
\end{remark}

\section{Problem Formulation}\label{sec:problem}
In each slot $t$, the BS selects the decision variables $\mathcal U_t=\{m_{i,t},N_{i,t},u_{i,t},p_{i,t}\}_{i\in\Kset}$, i.e., the mode, aperture, beam direction, and transmit power of every vehicle. We first state the constraints, then define the objective, and finally formulate the joint scheduling and resource allocation problem.

\subsection{Constraints}\label{sec:constraints}
\emph{RF-chain and power constraints.} Each active beam requires one RF chain, i.e.,
\begin{equation}
 |\Mset_t|\le N_b.
 \label{eq:c_hw}
\end{equation}
Besides the radiated power, every active beam consumes circuit power, which grows with its aperture. Following~\cite{mendezrial2016hybrid}, the total power consumption of the BS is
\begin{equation}
    p^{\mathrm{tot}}_t=p_0+|\Mset_t|\,p_{\mathrm{RF}}+\sum_{i\in\Mset_t}N_{i,t}\,p_{\mathrm{PS}}+\frac{1}{\eta_{\mathrm{PA}}}\sum_{i\in\Mset_t}p_{i,t},
 \label{eq:totpower}
\end{equation}
where the first three terms form the circuit power $p^{\mathrm{circ}}_t$, comprising the static power $p_0$, the power $p_{\mathrm{RF}}$ of each RF chain, and the power $p_{\mathrm{PS}}$ of each phase shifter, and $\eta_{\mathrm{PA}}$ is the power-amplifier efficiency. The total power must not exceed the budget $p^{\mathrm{tot}}_{\max}$, i.e.,
\begin{equation}
 p^{\mathrm{tot}}_t\le p^{\mathrm{tot}}_{\max},
 \label{eq:c_pow}
\end{equation}
which couples the aperture selection with the power allocation, since a larger aperture leaves less budget for radiated power.

\emph{Sensing AoI constraint.} The sensing AoI~\cite{kadota2018scheduling} of vehicle $i$ is the number of slots since its last detection, which evolves as $A_{i,t+1}=1+(1-\delta_{i,t})A_{i,t}$ with $A_{i,1}=1$. Since a stale track leads to beam misalignment, the long-term average sensing AoI of every vehicle must not exceed $A_{\max}$, i.e.,
\begin{equation} \limsup_{T\to\infty}\E\!\left[\frac1T\sum_{t=1}^{T}A_{i,t}\right]\le A_{\max},\qquad\forall i\in\Kset.
 \label{eq:c_aoi}
\end{equation}

\emph{Tracking accuracy constraint.} A recent detection does not guarantee an accurate track, since a detection with a low SINR yields a large measurement error. Moreover, a track may have a small actual error while being highly uncertain, and since the BS cannot distinguish this case from a large error, a narrow beam steered toward such a track is at high risk of misalignment. We therefore measure the tracking error of vehicle $i$ by the uncertainty-aware error
\begin{equation}
 \rho_{i,t}=\sqrt{\|\widehat{\mathbf x}_{i,t}-\mathbf x_{i,t}\|^2+[\boldsymbol\Sigma_{i,t}]_{11}+[\boldsymbol\Sigma_{i,t}]_{22}},
 \label{eq:risk}
\end{equation}
which combines the actual position error with the mean-squared position error predicted by the EKF~\cite{barshalom2001estimation} and is small only if the track is both accurate and confident. For a vehicle that has never been detected, we set $\rho_{i,t}=L_r/\sqrt2$. We require the long-term average tracking error of every vehicle to remain within the tolerance $\rho_{\max}$, i.e.,
\begin{equation}
 \E\Big[\frac1T\sum_{t=1}^{T}\rho_{i,t}\Big]\le\rho_{\max},\qquad\forall i\in\Kset.
 \label{eq:c_trk}
\end{equation}

\emph{Delay--reliability constraint.} Each packet must be delivered within its deadline with high probability, i.e., with the latency $\ell_i$ in \eqref{eq:latency},
\begin{equation}
 \Pr\big(\ell_i>D\big)\le\varepsilon_{\max},\qquad\forall i\in\Kset,
 \label{eq:c_time}
\end{equation}
where the probability is taken over the packets of vehicle $i$, and $\varepsilon_{\max}$ is the maximum tolerable violation probability.

\subsection{Objective Function}
Since the tracking accuracy determines both the sensing performance and the beam alignment, the objective has two components. First, the average tracking error over the vehicles can hide a few poorly tracked ones, whose beams are the most likely to be misaligned. We therefore use the upper-tail CVaR~\cite{rockafellar2000cvar} of the normalized tracking errors, i.e., the mean normalized error of the fraction $1-\alpha$ of worst-tracked vehicles for a confidence level $\alpha$. With $K_\alpha=(1-\alpha)K$ and the sorted errors $\rho_{(1),t}\ge\dots\ge\rho_{(K),t}$, it is given by
\begin{equation}
 \begin{aligned}
 \CVaR_\alpha(\boldsymbol\rho_t)=\frac{1}{K_\alpha\,\rho_{\max}}\bigg[&\sum_{k=1}^{\lfloor K_\alpha\rfloor}\rho_{(k),t} + \\[-1mm]
 &\big(K_\alpha-\lfloor K_\alpha\rfloor\big)\rho_{(\lfloor K_\alpha\rfloor+1),t}\bigg].
 \end{aligned}
 \label{eq:cvar}
\end{equation}
Second, intentional sensing is discouraged when the corresponding track is already fresh and accurate, through the per-slot sensing overhead cost
\begin{equation}
 c^{\mathrm{red}}_t=\frac1K\sum_{i\in\Kset}m^{\mathrm s}_{i,t}
 \left[\frac{A_{\max}-A_{i,t}}{A_{\max}-1}\right]_0^1\left[1-\frac{\rho_{i,t-1}}{\rho_{\max}}\right]_0^1.
 \label{eq:redcost}
\end{equation}
Thus, $c^{\mathrm{red}}_t$ weights each sensing action, i.e., each sensing-only or joint beam, by the freshness and accuracy of the track, whereas the opportunistic echoes of communication-only beams are not charged. The weight vanishes if either $A_{i,t}\ge A_{\max}$ or $\rho_{i,t-1}\ge\rho_{\max}$.

\subsection{Joint Scheduling and Resource Allocation Problem}
The joint scheduling and resource allocation problem minimizes the time-average CVaR of the tracking errors together with the sensing overhead cost, weighted by $\eta_{\mathrm{red}}\ge0$, subject to the constraints in Section~\ref{sec:constraints}, i.e.,
\begin{subequations}\label{eq:P1}
\begin{align}
\text{(P1)}\;\;&\min_{\{\mathcal U_t\}_{t=1}^{T}}\;\;
\E\Big[\frac1T\sum_{t=1}^{T}\big(\CVaR_\alpha(\boldsymbol\rho_t)+\eta_{\mathrm{red}}\,c^{\mathrm{red}}_t\big)\Big] \label{eq:P1obj}\\
&\;\text{s.t.}\;\; \eqref{eq:c_hw},\;\eqref{eq:c_pow},\;\eqref{eq:c_aoi},\;\eqref{eq:c_trk},\;\eqref{eq:c_time},\\
&\qquad\;\, m_{i,t}\in\{0,1,2,3\},\;\, u_{i,t}\in[-1,1],\;\;\forall i,t,\\
&\qquad\;\, p_{i,t}\ge0,\;\, N_{i,t}\in\{1,\dots,N\},\;\;\forall i,t.
\end{align}
\end{subequations}
Problem (P1) is a mixed-integer non-convex problem, which is challenging because i) the modes and apertures are discrete, whereas the beam directions and powers are continuous and enter the constraints non-convexly; ii) the decisions are coupled across vehicles through the shared resources and the interference, and across time through the tracks and the packet backlogs; iii) the problem is partially observable, since the BS observes only noisy and intermittent measurements instead of the true positions and the blockage and traffic states; and iv) the constraints act on different time scales, since only the RF-chain and power constraints are per-slot requirements, whereas the sensing AoI, tracking accuracy, and delay--reliability constraints are long-term stochastic constraints. We therefore address (P1) with a world model approach in Section~\ref{sec:dreamer_solution}.

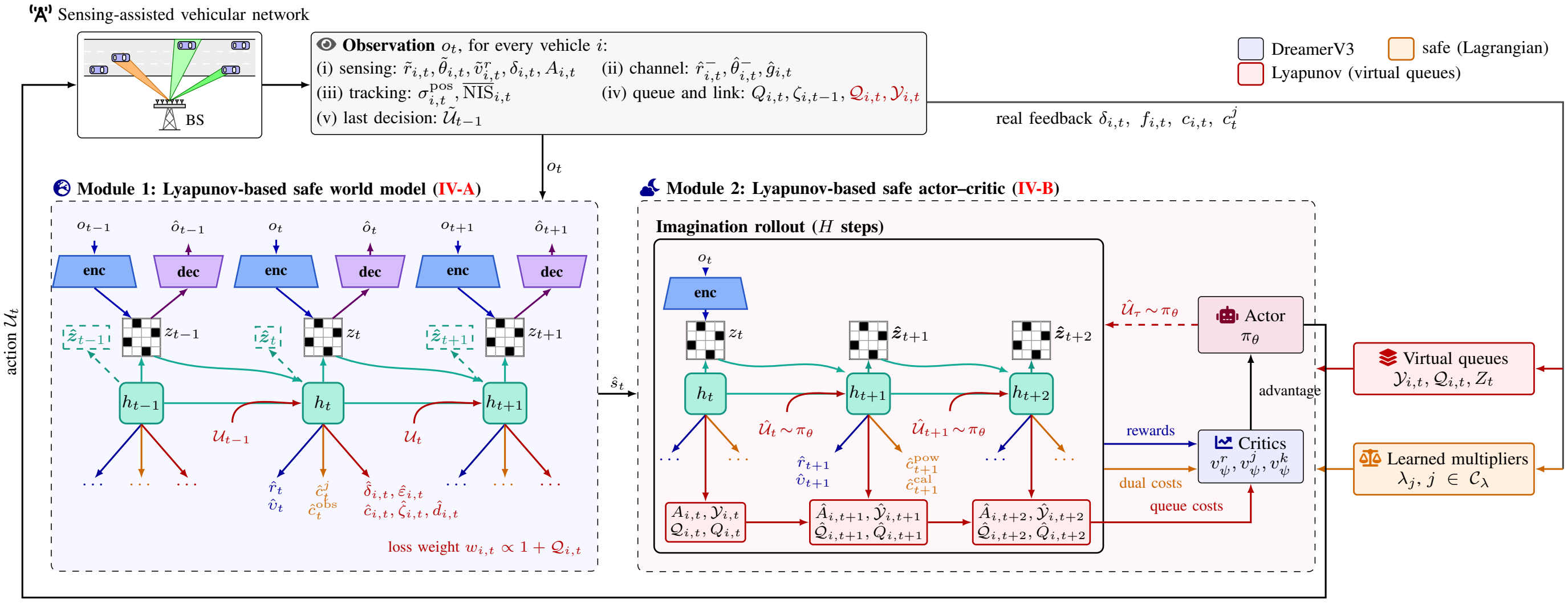
\begin{figure*}[t]
\centering
\resizebox{\textwidth}{!}{%
\begin{tikzpicture}[
font=\footnotesize, >={Latex[length=1.5mm]},
base/.style={draw,rounded corners=1.5pt,fill=blue!8,align=center,inner sep=2.5pt,minimum height=7.5mm},
safe/.style={draw=orange!80!black,line width=0.7pt,rounded corners=1.5pt,fill=orange!12,align=center,inner sep=2.5pt,minimum height=7.5mm},
lyap/.style={draw=red!70!black,line width=0.7pt,rounded corners=1.5pt,fill=red!7,align=center,inner sep=2.5pt,minimum height=7.5mm},
actor/.style={draw,rounded corners=1.5pt,fill=purple!12,align=center,inner sep=2.5pt,minimum height=7.5mm},
module/.style={draw,dashed,rounded corners=3pt,inner sep=1.8mm},
mtitle/.style={font=\footnotesize\bfseries,anchor=south west,inner sep=1pt},
lbl/.style={align=center,inner sep=1.5pt},
arr/.style={->,thick}, lyarr/.style={->,thick,red!70!black}, sfarr/.style={->,thick,orange!80!black},
blarr/.style={->,thick,blue!60!black},
hd/.style={draw=purple!60!black,fill=purple!12,rounded corners=1.5pt,align=center,inner sep=1.5pt,font=\scriptsize},
hst/.style={draw={rgb,255:red,20;green,150;blue,130},line width=0.8pt,
fill={rgb,255:red,175;green,240;blue,222},rounded corners=3pt,
minimum size=6.5mm,inner sep=1pt,font=\footnotesize},
encs/.style={trapezium,trapezium angle=78,minimum width=0pt,line width=0.7pt,
draw={rgb,255:red,40;green,90;blue,200},fill={rgb,255:red,140;green,180;blue,250},
minimum height=5mm,inner sep=1pt,font=\scriptsize\bfseries},
decs/.style={encs,shape border rotate=180,
draw={rgb,255:red,120;green,70;blue,200},fill={rgb,255:red,215;green,190;blue,250}},
det/.style={->,thick,draw={rgb,255:red,20;green,170;blue,150}},
pri/.style={->,dashed,thick,draw={rgb,255:red,20;green,150;blue,130}},
zgL/.pic={\draw[fill=white,line width=0.6pt] (-0.3,-0.3) rectangle (0.3,0.3);
\foreach \a/\b in {0/2,1/0,2/3,3/1}{\fill (-0.3+0.15*\a,0.15-0.15*\b) rectangle ++(0.15,0.15);}
\draw[step=0.15,gray!70] (-0.3,-0.3) grid (0.3,0.3);}
]
\begin{scope}[yshift=4.6cm]
\newcommand{\minicar}[2]{%
\begin{scope}[shift={(#1,#2)},scale=0.6]
\draw[fill=blue!30,rounded corners=1pt] (-0.3,-0.13) rectangle (0.3,0.13);
\draw[fill=white,rounded corners=0.5pt] (0.06,-0.09) rectangle (0.17,0.09);
\draw[fill=white,rounded corners=0.5pt] (-0.24,-0.08) rectangle (-0.16,0.08);
\end{scope}}
\begin{scope}[shift={(1.95,1.25)},scale=0.78]
\fill[gray!14] (-1.75,0.15) rectangle (1.75,0.9);
\foreach \y in {0.4,0.65} {\draw[white,dashed,line width=0.5pt] (-1.75,\y) -- (1.75,\y);}
\draw (-1.75,0.15) -- (1.75,0.15); \draw (-1.75,0.9) -- (1.75,0.9);
\coordinate (apx) at (0,-0.36);
\fill[orange!55,draw=orange!80!black,line width=0.3pt] (apx) -- (-0.95,0.62) -- (-1.15,0.45) -- cycle;
\fill[green!30,draw=green!50!black,line width=0.3pt] (apx) -- (0.1,0.9) -- (0.65,0.9) -- cycle;
\fill[green!55,draw=green!50!black,line width=0.3pt] (apx) -- (1.1,0.33) -- (1.2,0.2) -- cycle;
\fill[gray!35] (-0.32,-0.5) rectangle (0.32,-0.43); \draw (-0.32,-0.5) rectangle (0.32,-0.43);
\foreach \k in {-0.25,-0.15,-0.05,0.05,0.15,0.25} {\draw (\k,-0.43) -- (\k,-0.39); \draw[fill=white] (\k-0.03,-0.34) -- (\k,-0.39) -- (\k+0.03,-0.34) -- cycle;}
\draw[gray!70!black] (-0.04,-0.5) -- (-0.14,-0.95) (0.04,-0.5) -- (0.14,-0.95);
\draw[gray!70!black] (-0.04,-0.5) -- (0.09,-0.72) (0.04,-0.5) -- (-0.09,-0.72) (-0.09,-0.72) -- (0.14,-0.95) (0.09,-0.72) -- (-0.14,-0.95);
\draw (-0.22,-0.95) -- (0.22,-0.95);
\node[font=\scriptsize,anchor=west] at (0.17,-0.75) {BS};
\minicar{-1.45}{0.275} \minicar{-1.0}{0.525} \minicar{0.35}{0.775} \minicar{1.25}{0.275} \minicar{1.45}{0.775}
\end{scope}
\node[draw,rounded corners=2pt,inner sep=1mm,fit={(0.58,0.48) (3.32,1.97)}] (env) {};
\node[anchor=south] at (env.north) {\faBroadcastTower\ Sensing-assisted vehicular network};
\node[draw,rounded corners=2pt,fill=gray!6,align=left,inner sep=2.5pt,anchor=west] (obs) at (4.2,1.25)
{\icG{\faEye}\ \textbf{Observation} $o_t$, for every vehicle $i$:\\[1pt]
\begin{tabular}{@{}l@{\hspace{4mm}}l@{}}
(i) sensing: $\tilde r_{i,t},\tilde\theta_{i,t},\tilde v^r_{i,t},\delta_{i,t},A_{i,t}$ & (ii) channel: $\hat r^-_{i,t},\hat\theta^-_{i,t},\hat g_{i,t}$\\
(iii) tracking: $\sigma^{\mathrm{pos}}_{i,t},\overline{\mathrm{NIS}}_{i,t}$ & (iv) queue and link: $Q_{i,t},\zeta_{i,t-1},\textcolor{red!70!black}{\mathcal Q_{i,t},\mathcal Y_{i,t}}$\\
(v) last decision: $\tilde{\mathcal U}_{t-1}$ &
\end{tabular}};

\draw[arr] (env.east) -- (obs.west |- env.east);
\node[base,minimum height=3.5mm,minimum width=4mm,inner sep=0pt] (g1) at (19.2,1.8) {};
\node[anchor=west] at (g1.east) {DreamerV3};
\node[safe,minimum height=3.5mm,minimum width=4mm,inner sep=0pt] (g2) at (21.6,1.8) {};
\node[anchor=west] at (g2.east) {safe (Lagrangian)};
\node[lyap,minimum height=3.5mm,minimum width=4mm,inner sep=0pt] (g3) at (19.2,1.4) {};
\node[anchor=west] at (g3.east) {Lyapunov (virtual queues)};
\end{scope}
\foreach \x/\tl/\n in {1.5/t-1/1,4.4/t/2,7.3/t+1/3}{
\node[font=\scriptsize] (Ao\n) at (\x-0.75,3.55) {$o_{\tl}$};
\node[encs] (Ae\n) at (\x-0.75,2.85) {enc};
\node[font=\scriptsize] (Aoh\n) at (\x+0.75,3.55) {$\hat o_{\tl}$};
\node[decs] (Adc\n) at (\x+0.75,2.85) {dec};
\pic at (\x,1.8) {zgL}; \coordinate (Az\n) at (\x,1.8);
\node[font=\footnotesize,anchor=west,inner sep=1pt] at (\x+0.32,1.85) {$z_{\tl}$};
\node[draw,dashed,line width=0.7pt,draw={rgb,255:red,20;green,150;blue,130},
text={rgb,255:red,20;green,150;blue,130},
font=\footnotesize,inner sep=1.5pt] (Azh\n) at (\x-0.88,1.8) {$\boldsymbol{\hat z}_{\tl}$};
\node[hst] (Ah\n) at (\x,0.75) {$h_{\tl}$};
\draw[->,thick,blue!70!black] (Ao\n) -- (Ae\n.north);
\draw[->,thick,blue!70!black] (Ae\n.south) -- (\x-0.15,2.1);
\draw[->,thick,violet!80!black] (\x+0.15,2.1) -- (Adc\n.south);
\draw[->,thick,violet!80!black] (Adc\n.north) -- (Aoh\n);
\draw[det] (Ah\n.north) -- (\x,1.5);
\draw[pri] (Ah\n.north west) -- (Azh\n.south);
\coordinate (Pb\n) at (\x-0.75,-0.45);
\coordinate (Po\n) at (\x,-0.45);
\coordinate (Pr\n) at (\x+0.75,-0.45);
\draw[blarr] (Ah\n.south) -- (Pb\n);
\draw[sfarr] (Ah\n.south) -- (Po\n);
\draw[lyarr] (Ah\n.south) -- (Pr\n);
}
\foreach \n in {1,3}{
\node[text=blue!60!black,anchor=north,inner sep=1pt] at (Pb\n) {$\cdots$};
\node[text=orange!80!black,anchor=north,inner sep=1pt] at (Po\n) {$\cdots$};
\node[text=red!70!black,anchor=north,inner sep=1pt] at (Pr\n) {$\cdots$};
}
\node[font=\scriptsize,text=blue!60!black,anchor=north,align=center,inner sep=1pt] (Lb) at (Pb2)
{$\hat r_t$\\$\hat\upsilon_t$};
\node[font=\scriptsize,text=orange!80!black,anchor=north,align=center,inner sep=1pt] (Lo) at (Po2)
{$\hat c^{j}_t$\\$\hat c^{\mathrm{obs}}_t$};
\node[font=\scriptsize,text=red!70!black,anchor=north west,align=left,inner sep=1pt] (Lr) at ([xshift=-0.15cm]Pr2)
{$\hat\delta_{i,t},\hat\varepsilon_{i,t}$\\$\hat c_{i,t},\hat\zeta_{i,t},\hat d_{i,t}$};
\foreach \n/\m/\tl in {1/2/t-1,2/3/t}{
\draw[det] (Ah\n.east) -- (Ah\m.west);
\draw[det] ([shift={(0.2,-0.3)}]Az\n) to[out=-20,in=160] (Ah\m.north west);
\node[font=\scriptsize,text=red!70!black] (Aa\n) at ($(Ah\n)!0.5!(Ah\m)+(0,-0.55)$) {$\mathcal U_{\tl}$};
\draw[->,thick,red!70!black] (Aa\n.north) to[out=90,in=180] (Ah\m.west);
}
\node[lbl,text=red!70!black,anchor=south east,font=\scriptsize] (wl) at (8.6,-1.75) {loss weight $w_{i,t}\propto 1+\mathcal Q_{i,t}$};
\begin{scope}[on background layer]
\node[module,fill=blue!3,fit=(Azh1)(Ao1)(Aoh3)(Ah1)(Ah3)(Lr)(wl)] (m1) {};
\end{scope}
\node[mtitle] at (m1.north west) {\icB{\faGlobeEurope}\ Module 1: Lyapunov-based safe world model (\ref{sec:wm})};
\draw[arr] (7.9,0 |- obs.south) -- node[lbl,right]{$o_t$} (7.9,0 |- m1.north);
\begin{scope}[yshift=-1.25cm]
\node[font=\scriptsize] (Bo) at (10.5,4.3) {$o_t$};
\node[encs] (Be) at (10.5,3.75) {enc};
\draw[->,thick,blue!70!black] (Bo) -- (Be.north);
\draw[->,thick,blue!70!black] (Be.south) -- (10.5,3.3);
\foreach \x/\tl/\n in {10.5/t/1,13.1/t+1/2,15.7/t+2/3}{
\pic at (\x,3.0) {zgL}; \coordinate (Bz\n) at (\x,3.0);
\node[hst] (Bh\n) at (\x,2.15) {$h_{\tl}$};
\node[hd,draw=red!70!black,fill=red!7,line width=0.7pt] (Bq\n) at (\x,0.1)
{\ifnum\n=1 $A_{i,\tl},\mathcal Y_{i,\tl}$\\$\mathcal Q_{i,\tl},Q_{i,\tl}$\else $\hat A_{i,\tl},\hat{\mathcal Y}_{i,\tl}$\\$\hat{\mathcal Q}_{i,\tl},\hat Q_{i,\tl}$\fi};
\coordinate (Qb\n) at (\x-0.55,1.2);
\coordinate (Qo\n) at (\x+0.55,1.2);
\draw[blarr] (Bh\n.south) -- (Qb\n);
\draw[sfarr] (Bh\n.south) -- (Qo\n);
\draw[lyarr] (Bh\n.south) -- (Bq\n.north);
}
\foreach \n in {1,3}{
\node[text=blue!60!black,anchor=north,inner sep=1pt] at (Qb\n) {$\cdots$};
\node[text=orange!80!black,anchor=north,inner sep=1pt] at (Qo\n) {$\cdots$};
}
\node[font=\scriptsize,text=blue!60!black,anchor=north east,align=right,inner sep=1pt] at (Qb2)
{$\hat r_{t+1}$\\$\hat\upsilon_{t+1}$};
\node[font=\scriptsize,text=orange!80!black,anchor=north west,align=left,inner sep=1pt] at (Qo2)
{$\hat c^{\mathrm{pow}}_{t+1}$\\$\hat c^{\mathrm{cal}}_{t+1}$};
\node[font=\footnotesize,anchor=west,inner sep=1pt] at (10.82,3.1) {$z_{t}$};
\node[font=\footnotesize,anchor=west,inner sep=1pt] at (13.42,3.1) {$\boldsymbol{\hat z}_{t+1}$};
\node[font=\footnotesize,anchor=west,inner sep=1pt] (Bzl3) at (16.02,3.1) {$\boldsymbol{\hat z}_{t+2}$};
\draw[det] (Bh1.north) -- (10.5,2.7);
\draw[pri] (Bh2.north) -- (13.1,2.7);
\draw[pri] (Bh3.north) -- (15.7,2.7);
\foreach \n/\m/\tl in {1/2/t,2/3/t+1}{
\draw[det] (Bh\n.east) -- (Bh\m.west);
\draw[det] ([shift={(0.2,-0.3)}]Bz\n) to[out=-20,in=160] (Bh\m.north west);
\node[font=\scriptsize,text=red!70!black] (Ba\n) at ($(Bh\n)!0.5!(Bh\m)+(0,-0.55)$)
{$\hat{\mathcal U}_{\tl}\!\sim\!\pi_\theta$};
\draw[->,thick,red!70!black] (Ba\n.north) to[out=90,in=180] (Bh\m.west);
\draw[->,thick,red!70!black] (Bq\n.east) -- (Bq\m.west);
}
\coordinate (rtl) at (9.8,3.35);
\node[draw,line width=0.7pt,rounded corners=3pt,inner sep=1.2mm,
fit=(rtl)(Bo)(Bzl3)(Bq1)(Bq3)] (pB) {};
\node[mtitle] (rt) at (pB.north west) {Imagination rollout ($H$ steps)};
\end{scope}
\node[actor,text width=15mm,minimum height=9mm] (act) at (19.2,2.0) {\icA{\faRobot}\ Actor\\$\pi_\theta$};
\node[base,text width=15mm] (crit) at (19.2,-0.1) {\icB{\faChartLine}\ Critics\\$v^r_\psi,v^j_\psi,v^k_\psi$};
\coordinate (cw1) at ([yshift=2mm]crit.west);
\coordinate (cw2) at ([yshift=-2mm]crit.west);
\draw[blarr] (pB.east |- cw1) -- node[above,font=\scriptsize,text=blue!60!black]{rewards} (cw1);
\draw[sfarr] (pB.east |- cw2) -- node[below,font=\scriptsize,text=orange!80!black]{dual costs} (cw2);
\draw[lyarr] (Bq3.east) -| node[pos=0.3,above,font=\scriptsize,text=red!70!black]{queue costs} (crit.south);
\draw[arr] (crit.north) -- node[right,font=\scriptsize]{advantage} (act.south);
\draw[->,thick,dashed,red!70!black] (act.west) -- node[above,font=\scriptsize]{$\hat{\mathcal U}_\tau\!\sim\!\pi_\theta$} (pB.east |- act.west);
\coordinate (m2t) at ($(9.6,0 |- m1.north)+(0,-0.18)$);
\coordinate (m2b) at ($(9.6,0 |- m1.south)+(0,0.18)$);
\begin{scope}[on background layer]
\node[module,fill=purple!3,fit=(m2t)(m2b)(rt)(act)(crit)] (m2) {};
\end{scope}
\node[mtitle] (t2) at (m2.north west) {\icB{\faCloudMoon}\ Module 2: Lyapunov-based safe actor--critic (\ref{sec:ac})};
\draw[arr] (m1.east |- Bh1) -- node[lbl,above,pos=0.5,font=\scriptsize]{$\hat s_t$} (m2.west |- Bh1);
\node[lyap,text width=27mm,anchor=west] (rq) at ($(m2.east |- 0,1.3)+(0.6,0)$) {\icL{\faLayerGroup}\ Virtual queues\\$\mathcal Y_{i,t},\mathcal Q_{i,t},Z_t$};
\node[safe,text width=27mm,anchor=west] (mul) at ($(m2.east |- 0,-0.3)+(0.6,0)$) {\icS{\faBalanceScale}\ Learned multipliers\\$\lambda_j$, $j\in\mathcal C_\lambda$};
\draw[lyarr] (rq.west) -- (m2.east |- rq.west);
\draw[sfarr] (mul.west) -- (m2.east |- mul.west);
\coordinate (fb) at ($(rq.east)+(0.45,0)$);
\draw[thick,gray!60!black] ([yshift=-3mm]obs.east) -| node[lbl,below,pos=0.15,text=black]{real feedback $\delta_{i,t},\ f_{i,t},\ c_{i,t},\ c^j_t$} (fb |- mul.east);
\draw[lyarr] (fb |- rq.east) -- (rq.east);
\draw[sfarr] (fb |- mul.east) -- (mul.east);
\draw[arr] (act.east) -- ++(0.35,0) |- (0,-2.35) -- (-0.4,-2.35) |- node[lbl,pos=0.25,rotate=90,above]{action $\mathcal U_t$} (env.west);
\end{tikzpicture}%
}
\caption{Proposed \method{} framework. Module~1 is the world model unrolled over time, with stochastic states $z_t$, priors $\hat z_t$, deterministic states $h_t$, and reward, cost, event, and queue heads. In Module~2, the imagination rollout starts from $\hat s_t=(h_t,z_t)$ and the observed queues, propagates $\hat A_{i,\tau}$, $\hat{\mathcal Y}_{i,\tau}$, $\hat{\mathcal Q}_{i,\tau}$, and $\hat Q_{i,\tau}$ into queue costs, and updates the actor with the advantages of the critics. Red marks the terms that use $\mathcal Y_{i,t}$, $\mathcal Q_{i,t}$, and $Z_t$.}
\label{fig:architecture}
\vspace{-4pt}
\end{figure*}

\section{Proposed \method{} Approach} \label{sec:dreamer_solution}
To solve (P1), we propose \method{}, which extends DreamerV3~\cite{hafner2025dreamerv3} by embedding Lyapunov virtual queues~\cite{neely2010stochastic} for the AoI and the reliability into world model imagination and actor--critic learning, whereas learned multipliers, as in SafeDreamer~\cite{huang2024safedreamer}, are used only for the total power and tracking constraints. As illustrated in Fig.~\ref{fig:architecture}, the constraints of (P1) are thus addressed at three levels, i.e., the world model predicts the reward, the constraint costs, the detections, and the packet outcomes (Section~\ref{sec:wm}), the actor--critic combines the learned multipliers with the imagined queue-drift costs (Section~\ref{sec:ac}), and the action shield enforces the RF-chain and power constraints in every slot and protects packets that approach their deadlines (Section~\ref{sec:guards}), where the training procedure is also summarized.

\subsection{Lyapunov-Based Safe World Model Learning}\label{sec:wm}

\subsubsection{Constrained POMDP}\label{sec:pomdp}
Since the BS cannot fully observe the network state, (P1) is reformulated as a constrained POMDP with the following elements.

\emph{Environment state and observation.} The environment state $s_t=(s^{\mathrm h}_t,o_t)$ consists of a hidden part $s^{\mathrm h}_t$, which comprises the quantities that the BS cannot measure, i.e., the true state vectors $\{\boldsymbol\xi_{i,t}\}$ and the blockage and traffic source states, and an observed part $o_t$, which collects the quantities available at the BS, i.e., its measurements, EKF beliefs, queues, and previous decisions. Hence, the BS observes $s_t$ only partially, and the world model infers a latent state $\hat s_t$, i.e., a belief over $s_t$, from the history of observations and actions.

For every vehicle $i$, $o_t$ contains 30 normalized features in five groups, namely (i) the sensing features, i.e., the last measured range, sine and cosine of the angle, and radial velocity, the sensing SINR, the detection indicator $\delta_{i,t}$, and the AoI $A_{i,t}$; (ii) the channel features derived from the predicted belief, i.e., the estimated range, spatial frequency, and angle cosine, the logarithmic path gain, the angular uncertainty, and an indicator of a valid track; (iii) the tracking features, i.e., the position uncertainty, the angle uncertainty of the last measurement, $\overline{\mathrm{NIS}}_{i,t}$ in \eqref{eq:nis}, and an indicator of a newly initiated track; (iv) the queue and link features, i.e., $Q_{i,t}$, the waiting time of the head-of-line packet, the last arrival $\zeta_{i,t-1}$, whether the last transmission delivered a packet, the last estimated communication SINR, whether $\mu_{i,t-1}>0$, and the AoI debts $\mathcal Y_{i,t}$ in \eqref{eq:aoiqueue} and the reliability debts $\mathcal Q_{i,t}$ in \eqref{eq:debt}; and (v) the decision features, i.e., the last executed mode, power, beam direction, aperture, and achievable payload $R_{i,t-1}\Delta t$, which let the policy account for the corrections of the action shield (Section~\ref{sec:guards}).

\emph{State transition.} Since $s_{t+1}$ depends only on $s_t$ and $\mathcal U_t$, the transition kernel $\Pr(s_{t+1}\mid s_t,\mathcal U_t)$ is Markov. Its hidden part factorizes over the vehicles into the mobility model \eqref{eq:mobility}, the blockage chain \eqref{eq:blockage}, and the ON/OFF traffic source, which evolve independently of the action. The observed part then follows deterministically from $s_t$, $\mathcal U_t$, and the measurement noise, since the action determines the sensing SINRs \eqref{eq:sensingsinr}, and hence the detections and measurements \eqref{eq:measurement} that update the EKF beliefs and the AoI, and the service \eqref{eq:service} that updates the queues \eqref{eq:queue} and the virtual queues \eqref{eq:aoiqueue} and \eqref{eq:debt}.

\emph{Action and reward.} The action is $\mathcal U_t$, and, following \eqref{eq:P1obj}, the reward is $r_t=-\CVaR_\alpha(\boldsymbol\rho_t)-\eta_{\mathrm{red}}\,c^{\mathrm{red}}_t$. During simulator interaction, the reward and $c^{\mathrm{trk}}_t$ use privileged tracking errors, obtained by comparing the EKF estimates with the true vehicle positions together with the EKF covariance, whereas the deployed policy uses only $o_t$.

\emph{Costs.} The constraints are represented by three normalized costs $c^j_t$, $j\in\mathcal C=\{\mathrm{aoi},\mathrm{pow},\mathrm{trk}\}$, namely, the worst-vehicle age $c^{\mathrm{aoi}}_t=\max_{i}A_{i,t}/A_{\max}$, the total power $c^{\mathrm{pow}}_t=p^{\mathrm{tot}}_t/p^{\mathrm{tot}}_{\max}$, and the worst-vehicle tracking error $c^{\mathrm{trk}}_t=\max_{i}\rho_{i,t}/\rho_{\max}$. The AoI cost only audits the calibration of the world model, since the AoI is controlled by per-vehicle Lyapunov queues rather than a learned multiplier.

\emph{AoI virtual queues.} The AoI virtual queues track the long-term requirements in \eqref{eq:c_aoi} by accumulating AoI debt as
\begin{equation}
 \mathcal Y_{i,t+1}=\Big[\mathcal Y_{i,t}+\frac{A_{i,t+1}}{A_{\max}}-1\Big]^+,\qquad \mathcal Y_{i,1}=0.
 \label{eq:aoiqueue}
\end{equation}
The queue $\mathcal Y_{i,t}$ is associated with the vehicle index $i$ and is not reset at episode boundaries, so that an episode reset cannot erase the accumulated sensing debt.

\emph{Reliability virtual queues.} The delay--reliability constraint \eqref{eq:c_time} limits the fraction of failures among the resolved, i.e., delivered or failed, packets of each vehicle, which is a ratio of rare events that cannot be expressed as a per-slot cost. This ratio is therefore tracked by the per-vehicle virtual queue
\begin{equation}
 \mathcal Q_{i,t+1}=\big[\mathcal Q_{i,t}+f_{i,t}-\varepsilon_{\max}\,c_{i,t}\big]^+,\qquad \mathcal Q_{i,1}=0,
 \label{eq:debt}
\end{equation}
which is computed from the observed packet outcomes. Unlike the physical queue $Q_{i,t}$ in \eqref{eq:queue}, which counts packets, $\mathcal Q_{i,t}$ counts reliability debt, i.e., it grows by $1-\varepsilon_{\max}$ with every failure and shrinks by $\varepsilon_{\max}$ with every delivered packet, and thus measures how far vehicle $i$ is behind its reliability target. The following lemma links both queues to the constraints.

\begin{lemma}[Constraints from queue stability]\label{lem:queues}
For every vehicle $i$ and slot $t$, counted from the most recent initialization of the respective queue,
\begin{equation}
 \frac1t\sum_{\tau=1}^{t}\frac{A_{i,\tau+1}}{A_{\max}}\le1+\frac{\mathcal Y_{i,t+1}}{t},\,\,
 \frac{F_{i,t}}{C_{i,t}}\le\varepsilon_{\max}+\frac{\mathcal Q_{i,t+1}}{C_{i,t}},
 \label{eq:queuebounds}
\end{equation}
where the second bound requires $C_{i,t}>0$. Consequently, if $\mathcal Y_{i,t}$ is mean-rate stable~\cite{neely2010stochastic}, i.e., $\lim_{t\to\infty}\E[\mathcal Y_{i,t}]/t=0$, then \eqref{eq:c_aoi} is satisfied, and if $\mathcal Q_{i,t}$ is rate stable, i.e., $\lim_{t\to\infty}\mathcal Q_{i,t}/t=0$ with probability one, and the packets of vehicle $i$ are resolved at a positive rate, then the empirical violation probability of vehicle $i$ satisfies \eqref{eq:c_time} in the long run.
\end{lemma}
\begin{proof}
Since $[z]^+\ge z$, \eqref{eq:aoiqueue} and \eqref{eq:debt} give $\mathcal Y_{i,\tau+1}-\mathcal Y_{i,\tau}\ge A_{i,\tau+1}/A_{\max}-1$ and $\mathcal Q_{i,\tau+1}-\mathcal Q_{i,\tau}\ge f_{i,\tau}-\varepsilon_{\max}c_{i,\tau}$. Summing over $\tau=1,\dots,t$ with $\mathcal Y_{i,1}=\mathcal Q_{i,1}=0$ and dividing by $t$ and $C_{i,t}$, respectively, yields \eqref{eq:queuebounds}. If $\mathcal Q_{i,t}/t\to0$ and $C_{i,t}/t\to\bar c_i>0$, then $\mathcal Q_{i,t+1}/C_{i,t}\to0$.
\end{proof}

\subsubsection{Model Components}
As in DreamerV3~\cite{hafner2025dreamerv3}, the world model is a recurrent state-space model (RSSM) with model state $\hat s_t=(h_t,z_t)$, composed of a deterministic recurrent state $h_t$ and a stochastic representation $z_t$ of categorical variables, which serves as the learned belief of the BS about $s_t$. We extend it with cost, event, and queue predictors, which yields the components
{\allowdisplaybreaks
\begin{align*}
 &\text{Sequence model:} && h_t=f_\phi(h_{t-1},z_{t-1},\mathcal U_{t-1}),\\
 &\text{Encoder:} && z_t\sim q_\phi(z_t\mid h_t,o_t),\\
 &\text{Dynamics predictor:} && \hat z_t\sim p_\phi(\hat z_t\mid h_t),\\
 &\text{Reward, continue, decoder:} && \hat r_t,\;\hat\upsilon_t,\;\hat o_t\sim p_\phi(\cdot\mid\hat s_t),\\
 &\text{Cost predictor:} && \hat c^{j}_t,\;\hat c^{\mathrm{obs}}_t\sim p_\phi(\cdot\mid\hat s_t),\;\; j\in\mathcal C,\\
 &\text{Detection predictor:} && \hat\delta_{i,t}=\Pr\nolimits_\phi(\delta_{i,t}=1\mid\hat s_t),\\
 &\text{Failure predictor:} && \hat\varepsilon_{i,t}=\Pr\nolimits_\phi(f_{i,t}>0\mid\hat s_t),\\
 &\text{Queue predictor:} && \hat c_{i,t},\;\hat\zeta_{i,t},\;\hat d_{i,t}\sim p_\phi(\cdot\mid\hat s_t),
\end{align*}}where $\phi$ collects the world model parameters, $\hat\upsilon_t$ is the predicted probability that the episode continues, and $\hat c_{i,t}$, $\hat\zeta_{i,t}$, and $\hat d_{i,t}$ are the predicted number of resolved packets, arrival probability, and deadline pressure of vehicle $i$. The deadline pressure is $d_{i,t}=\min\{\ell^{\mathrm{hol}}_{i,t},D\}/D\in[0,1]$, where $\ell^{\mathrm{hol}}_{i,t}$ is the waiting time of the head-of-line packet, and $d_{i,t}=0$ if the queue is empty. The encoder and the decoder use only $o_t$, so the world model relies only on the information available at the BS. Since the sequence model receives the sampled action $\mathcal U_{t-1}$, the executed action enters only through the decision features in $o_t$. The decoder reconstructs these features and the debts, so that $\hat s_t$, on which the actor acts, retains them. Besides the costs $c^j_t$, the cost predictor estimates the observable tracking risk
\begin{equation}
 c^{\mathrm{obs}}_t=\max_{i}\Big[\frac{\sigma^{\mathrm{pos}}_{i,t}\,\iota_{i,t}}{\rho_{\max}}+w_A\frac{\min\{A_{i,t},A_{\max}\}}{A_{\max}}\Big],
 \label{eq:proxy}
\end{equation}
where $\sigma^{\mathrm{pos}}_{i,t}=\sqrt{[\boldsymbol\Sigma_{i,t}]_{11}+[\boldsymbol\Sigma_{i,t}]_{22}}$ is the position uncertainty, $\iota_{i,t}=\min\big\{\iota_{\max},\sqrt{\max\{\overline{\mathrm{NIS}}_{i,t}/3,1\}}\big\}$ inflates it for inconsistent tracks, and $w_A$ weights the AoI. Unlike $c^{\mathrm{trk}}_t$, $c^{\mathrm{obs}}_t$ can be computed at the BS, and it is normalized by $\rho_{\max}$ in the same way. Since detections and packet failures are binary, the detection and failure predictors are per-vehicle binary classifiers. The cost and queue predictors use larger networks than the reward predictor, and their gradients also shape $\hat s_t$, so that the model state retains the constraint-relevant information.

\subsubsection{Loss Function}
Following DreamerV3, the world model is trained end to end on replayed sequences by minimizing
\begin{equation}
 \mathcal L(\phi)=\E\Big[\sum\nolimits_t\big(\beta_{\mathrm{pred}}\mathcal L_{\mathrm{pred}}+\beta_{\mathrm{dyn}}\mathcal L_{\mathrm{dyn}}+\beta_{\mathrm{rep}}\mathcal L_{\mathrm{rep}}+\mathcal L_{\mathrm{safe}}\big)\Big],
 \label{eq:wmloss}
\end{equation}
where the prediction loss $\mathcal L_{\mathrm{pred}}$ is the negative log-likelihood of $o_t$, $r_t$, and the continuation flag, and the dynamics and representation losses $\mathcal L_{\mathrm{dyn}}=\max\{1,\mathrm{KL}[\mathrm{sg}(q_\phi)\,\|\,p_\phi]\}$ and $\mathcal L_{\mathrm{rep}}=\max\{1,\mathrm{KL}[q_\phi\,\|\,\mathrm{sg}(p_\phi)]\}$, with the stop-gradient operator $\mathrm{sg}(\cdot)$ and the Kullback--Leibler (KL) divergence, align the dynamics predictor and the encoder~\cite{hafner2025dreamerv3}. The safety loss
\begin{equation}
\begin{aligned}
 \mathcal L_{\mathrm{safe}}{}&=\beta_c\Big(\sum\nolimits_{j\in\mathcal C}\mathcal L_{c^j}+\mathcal L_{c^{\mathrm{obs}}}\Big)\\
 &+\frac1K\sum\nolimits_{i\in\Kset}\Big[\mathcal L^{\mathrm{det}}_{i}+w_{i,t}\big(\mathcal L^{\mathrm{fail}}_{i}+\mathcal L^{\mathrm{res}}_{i}+\mathcal L^{\mathrm{dl}}_{i}\big)+\mathcal L^{\mathrm{arr}}_{i}\Big]
\end{aligned}
\label{eq:safeloss}
\end{equation}
collects the losses of the cost, event, and queue predictors, where $\mathcal L^{\mathrm{det}}_i$, $\mathcal L^{\mathrm{fail}}_i$, and $\mathcal L^{\mathrm{arr}}_i$ are the binary cross entropies of the detection, failure, and arrival predictors of vehicle $i$, in which failures are weighted by $w_f$ to compensate for their rarity, $\mathcal L^{\mathrm{res}}_i$ and $\mathcal L^{\mathrm{dl}}_i$ are the mean squared errors of its resolution and deadline predictors, and $\beta_c$ weights the cost losses. The Lyapunov weight $w_{i,t}=(1+\mathcal Q_{i,t})\big/\big(\frac1K\sum_{i'\in\Kset}(1+\mathcal Q_{i',t})\big)$ gives more training signal to vehicles that lag behind their reliability target.

\subsection{Lyapunov-Based Safe Actor--Critic Learning}\label{sec:ac}

\subsubsection{Reliability Drift and System Queue}
Since the delay--reliability constraint \eqref{eq:c_time} concerns a per-vehicle ratio of rare events, it is not well suited to a learned multiplier; instead, Lemma~\ref{lem:queues} turns it into a requirement on the stability of the per-vehicle virtual queues. With the Lyapunov function $\Phi_t=\frac12\sum_{i\in\Kset}\mathcal Q_{i,t}^2$, the one-slot drift satisfies $\Phi_{t+1}-\Phi_t\le \Upsilon+\sum_{i\in\Kset}\mathcal Q_{i,t}\big(f_{i,t}-\varepsilon_{\max}c_{i,t}\big)$ for a finite constant $\Upsilon$~\cite{neely2010stochastic}, since the number of packets resolved per slot is bounded. Since the traffic of every vehicle is reinitialized and $\mathcal Q_{i,t}$ is reset at every episode boundary in the episodic experiments, the second bound in \eqref{eq:queuebounds} is a finite-sample certificate of the per-vehicle failure fraction within each episode, but not by itself an asymptotic per-vehicle guarantee across episodes. To prevent the resets from erasing the accumulated reliability debt of the system, the BS additionally maintains the system virtual queue
\begin{equation}
 Z_{t+1}=\Big[Z_t+\sum\nolimits_{i\in\Kset}\big(f_{i,t}-\varepsilon_{\max}\,c_{i,t}\big)\Big]^+,\qquad Z_1=0,
 \label{eq:sysqueue}
\end{equation}
which pools the outcomes of all vehicles, is computed from the observed packet outcomes, and persists across episodes. By the argument of Lemma~\ref{lem:queues}, rate stability of $Z_t$ implies the pooled long-run reliability constraint, but it does not replace the per-vehicle condition. \method{} therefore retains the individual queues in the queue-weighted drift and adds a worst-vehicle rolling cost, both defined next, so that a poorly served vehicle is not hidden by the others. These bounds hold for any policy, and the action shield enforces \eqref{eq:c_hw} and \eqref{eq:c_pow} in every slot. Whether the learned policy keeps the queues stable, and hence satisfies \eqref{eq:c_aoi} and \eqref{eq:c_time}, as well as the tracking constraint \eqref{eq:c_trk}, is not guaranteed and is verified empirically in Section~\ref{Results}.

\subsubsection{Imagined Queue Costs}
The imagination rollout trains the actor and the critics on trajectories imagined by the world model over a horizon $H$, starting from replayed model states together with the corresponding observed ages and virtual queues. Since a detection resets the age to one, the age and the AoI queue of vehicle $i$ are propagated with the predicted detection probability as
\begin{equation}
\begin{aligned}
 \hat A_{i,\tau+1}&=\hat\delta_{i,\tau}+(1-\hat\delta_{i,\tau})(\hat A_{i,\tau}+1),\\
 \hat{\mathcal Y}_{i,\tau+1}&=\Big[\hat{\mathcal Y}_{i,\tau}+\frac{\hat A_{i,\tau+1}}{A_{\max}}-1\Big]^+,
\end{aligned}
\label{eq:aoirollout}
\end{equation}
starting from the observed $A_{i,t}$ and $\mathcal Y_{i,t}$. The queue-dependent term of the drift bound of the Lyapunov function $\frac12\sum_{i\in\Kset}\mathcal Y_{i,t}^2$ then gives the AoI drift cost
\begin{equation}
 \hat c^{\mathrm{aoiq}}_\tau=\frac1K\sum\nolimits_{i\in\Kset}\hat{\mathcal Y}_{i,\tau}\Big(\frac{\hat A_{i,\tau+1}}{A_{\max}}-1\Big),
 \label{eq:aoidrift}
\end{equation}
which is negative when fresh detections repay accumulated debt. The AoI term in \eqref{eq:proxy} serves a different purpose, because the EKF covariance of an unsensed track grows only with the assumed process noise and can understate the actual error of a stale track. This term affects the policy only through the tracking cost, to which it contributes at most $w_A$.

Similarly, the reliability queues are propagated with the predicted outcomes, i.e., $\hat{\mathcal Q}_{i,\tau+1}=[\hat{\mathcal Q}_{i,\tau}+\hat\varepsilon_{i,\tau}-\varepsilon_{\max}\hat c_{i,\tau}]^+$, starting from the observed $\mathcal Q_{i,t}$. Since at most one packet joins the queue per slot, at most one expires per slot, i.e., $f_{i,t}\in\{0,1\}$, so that $\hat\varepsilon_{i,\tau}$ is also the expected number of failures. With the normalized predicted drift $\hat\Delta_{i,\tau}=(\hat\varepsilon_{i,\tau}-\varepsilon_{\max}\hat c_{i,\tau})/\varepsilon_{\max}$, the delay--reliability constraint is represented by four imagined costs, which, together with \eqref{eq:aoidrift}, form the queue costs $\hat c^k_\tau$, $k\in\mathcal D=\{\mathrm{aoiq},\mathrm{sys},\mathrm{que},\mathrm{phy},\mathrm{rol}\}$, namely, (i) the pooled drift $\hat c^{\mathrm{sys}}_\tau=\sum_{i\in\Kset}\hat\Delta_{i,\tau}$; (ii) the queue-weighted drift $\hat c^{\mathrm{que}}_\tau=\sum_{i\in\Kset}\hat{\mathcal Q}_{i,\tau}\hat\Delta_{i,\tau}$, which follows the drift bound above; (iii) the backlog urgency
\begin{equation}
 \hat c^{\mathrm{phy}}_\tau=\frac1K\sum\nolimits_{i\in\Kset}\frac{\hat Q_{i,\tau}}{1+\hat Q_{i,\tau}}\,\hat d_{i,\tau},
 \label{eq:urgency}
\end{equation}
where the imagined physical queue $\hat Q_{i,\tau+1}=[\hat Q_{i,\tau}+\hat\zeta_{i,\tau}-\hat c_{i,\tau}]^+$ starts from the observed $Q_{i,t}$ in \eqref{eq:queue}, and the bounded backlog $\hat Q_{i,\tau}/(1+\hat Q_{i,\tau})$ scales the deadline pressure of the head-of-line packet; and (iv) the rolling excess
\begin{equation*}
 \hat c^{\mathrm{rol}}_\tau=\Big(\Big[\max_{i}\frac{\bar\varepsilon_{i,\tau}}{\varepsilon_{\max}}-\varepsilon_{\mathrm{tr}}\Big]^+\Big)^2,\qquad \bar\varepsilon_{i,\tau}=\frac{F^W_{i,\tau}+\varepsilon_{\max}\tilde C_{i,\tau}}{C^W_{i,\tau}+\tilde C_{i,\tau}},
 \label{eq:rolling}
\end{equation*}
where $F^W_{i,\tau}$ and $C^W_{i,\tau}$ are the numbers of failed and resolved packets among the last $W$ resolved packets of vehicle $i$. In imagination, the window is advanced with the predicted outcomes, and the expected overflow beyond $W$ is evicted with the current window failure fraction. The $\tilde C_{i,\tau}=\max\{C_0-C^W_{i,\tau},0\}$ virtual packets at the target rate keep $\bar\varepsilon_{i,\tau}$ well defined until $C_0$ packets have been resolved, and $\varepsilon_{\mathrm{tr}}$ is the normalized training limit.

\subsubsection{Critics}
Since $c^{\mathrm{trk}}_t$ depends on the privileged tracking error, which is unavailable in imagination, it is replaced by the calibrated tracking cost $\hat c^{\mathrm{cal}}_\tau=\max\{\omega\,\hat c^{\mathrm{trk}}_\tau,\hat c^{\mathrm{obs}}_\tau\}$, which never falls below the observable risk in \eqref{eq:proxy}. The scale $\omega$ corrects the optimism of the world model and is adapted from the ratio of the moving averages of the observed and imagined tracking costs, $\bar J_{\mathrm{trk}}$ and $\hat J_{\mathrm{trk}}$, i.e., $\omega\leftarrow\exp\big(\kappa_\omega\log\omega+(1-\kappa_\omega)\log\clip(\bar J_{\mathrm{trk}}/\hat J_{\mathrm{trk}},1,\omega_{\max})\big)$ with the smoothing factor $\kappa_\omega$, so that $\omega\in[1,\omega_{\max}]$. For the reward and for every cost, a critic $v^{k}_\psi$, $k\in\{r\}\cup\mathcal C\cup\mathcal D$, is trained on the $\lambda$-return~\cite{hafner2025dreamerv3}
\begin{equation}
 R^{k}_\tau=\varkappa^{k}_\tau+\gamma\hat\upsilon_\tau\big((1-\kappa_{\mathrm{ret}})\,v^{k}_\psi(\hat s_{\tau+1})+\kappa_{\mathrm{ret}}R^{k}_{\tau+1}\big),
 \label{eq:lret}
\end{equation}
with $R^{k}_{H}=v^{k}_\psi(\hat s_H)$, where $\varkappa^k_\tau$ is $\hat r_\tau$, $\hat c^{\mathrm{aoi}}_\tau$, $\hat c^{\mathrm{pow}}_\tau$, $\hat c^{\mathrm{cal}}_\tau$, or $\hat c^k_\tau$ with $k\in\mathcal D$, $\gamma$ is the discount factor, and $\kappa_{\mathrm{ret}}$ weights the bootstrapped values.

\begin{algorithm}[t]
\caption{Training Procedure of \method{}}\label{alg:lwm}
\begin{algorithmic}[1]
\LState{Initialize $\phi$, $\theta$, $\psi$, $\omega$, $\lambda_j$ for $j\in\mathcal C_\lambda$, $\mathcal Y_{i,1}=\mathcal Q_{i,1}=0$, and $Z_1=0$}
\While{the training budget is not exhausted}
 \LState{Observe $o_t$, sample $\mathcal U_t\sim\pi_\theta$, and execute the shielded action $\tilde{\mathcal U}_t$}
 \LState{Update $\mathcal Y_{i,t+1}$, $\mathcal Q_{i,t+1}$, and $Z_{t+1}$ by \eqref{eq:aoiqueue}, \eqref{eq:debt}, and \eqref{eq:sysqueue}, and store $o_t$, $\mathcal U_t$, $r_t$, and the targets in the buffer}
 \For{each gradient step}
  \LState{Update the world model by minimizing \eqref{eq:wmloss}}
  \LState{Imagine $H$ steps, propagate $\hat A_{i,\tau}$, $\hat{\mathcal Y}_{i,\tau}$, $\hat{\mathcal Q}_{i,\tau}$, $\hat Q_{i,\tau}$, and the rolling windows, and compute $\hat c^k_\tau$, $k\in\mathcal D$}
  \LState{Update $\lambda_j$, $j\in\mathcal C_\lambda$, by \eqref{eq:dual}, set $\lambda_{\mathrm{sys}}=Z_t$, and adapt $\omega$}
  \LState{Update the critics on \eqref{eq:lret} and the actor by maximizing \eqref{eq:adv}}
 \EndFor
\EndWhile
\end{algorithmic}
\end{algorithm}

\subsubsection{Actor and Dual Updates}
As in SafeDreamer~\cite{huang2024safedreamer}, the total power and tracking constraints are handled by Lagrangian relaxation, i.e., each has a learned nonnegative multiplier $\lambda_j$, $j\in\mathcal C_\lambda=\{\mathrm{pow},\mathrm{trk}\}$, that penalizes its cost. Unlike the AoI and the packet outcomes, the tracking error in \eqref{eq:risk} depends on the true vehicle positions, which the BS does not observe, so a virtual queue for \eqref{eq:c_trk} could be neither computed at the BS nor propagated in imagination, and a learned multiplier on the calibrated cost $\hat c^{\mathrm{cal}}_\tau$ is used instead. Since the action shield (Section~\ref{sec:guards}) guarantees the total power constraint in every executed action, $\lambda_{\mathrm{pow}}$ acts as a safeguard against world model errors in the predicted power cost. With the normalized advantages $\mathrm{Adv}^k_\tau=(R^k_\tau-v^k_\psi(\hat s_\tau))/S^k$, where $S^k$ is the return scale of DreamerV3~\cite{hafner2025dreamerv3}, the actor $\pi_\theta(\mathcal U_\tau\mid\hat s_\tau)$ maximizes
\begin{equation}
 \mathrm{Adv}_\tau=\mathrm{Adv}^r_\tau-\sum\nolimits_{j\in\mathcal C_\lambda}\lambda_j\mathrm{Adv}^j_\tau-\sum\nolimits_{k\in\mathcal D}\lambda_k\mathrm{Adv}^k_\tau
 \label{eq:adv}
\end{equation}
plus an entropy bonus with coefficient $3\times10^{-4}$. For every vehicle, the actor outputs a categorical distribution over the four modes and one over the $N$ apertures, each mixed with $1\%$ of the uniform distribution, and a Gaussian distribution over the beam direction and the power, whose mean is bounded by $\tanh(\cdot)$ and whose standard deviation lies in $[0.1,1]$. The Gaussian samples are clipped to $[-1,1]$, and a power sample $a$ is mapped to the fraction $(a+1)/2$ of the power budget before the action shield. All heads are trained by the likelihood-ratio gradient $\nabla_\theta\log\pi_\theta\,\mathrm{sg}(\mathrm{Adv}_\tau)$, without reparameterization. The weights of the queue costs are not learned, i.e., $\lambda_{\mathrm{sys}}=Z_t$ is given by \eqref{eq:sysqueue}, whereas $\lambda_{\mathrm{aoiq}}=\lambda_{\mathrm{que}}=1$, $\lambda_{\mathrm{phy}}=w_{\mathrm{phy}}$, and $\lambda_{\mathrm{rol}}=w_{\mathrm{rol}}$ are fixed. The weight $\lambda_{\mathrm{sys}}$ is zero while the vehicles jointly meet the reliability target, increases only when failures actually occur, and decreases as packets are delivered. Unlike a learned multiplier, it therefore reacts to observed packet outcomes rather than to model predictions. Similarly, the virtual queue $\mathcal X_{t+1}=[\mathcal X_t+c^{\mathrm{red}}_t-\bar c^{\mathrm{red}}]^+$ weights the predicted sensing overhead cost. The power, beam direction, and aperture of an idle vehicle, i.e., one with $m_{i,\tau}=0$, do not affect the environment and are therefore masked out of the log-likelihood and the entropy. The multipliers $\lambda_j$ are updated by dual ascent as
\begin{equation}
 \lambda_j\leftarrow\clip\big(\lambda_j+\eta_\lambda\big(\max\{\hat J_j,\bar J_j\}-d_j\big),0,\lambda_{\max}\big),
 \label{eq:dual}
\end{equation}
where $\hat J_j$ is the mean imagined cost and $\bar J_j$ is an exponential moving average of the observed cost. Since both costs are normalized by their physical limits, $d_j=1$. Taking the maximum of the imagined and observed costs prevents an optimistic world model from relaxing the constraints.

\begin{table}[t]
\caption{Simulation and Learning Parameters}
\label{tab:system}
\centering
\footnotesize
\setlength{\tabcolsep}{2pt}
\resizebox{\columnwidth}{!}{%
\begin{tabular}{@{}ll@{\hspace{6pt}}ll@{}}
\toprule
Parameter & Value & Parameter & Value\\
\midrule
\multicolumn{4}{@{}l}{\textbf{Network}}\\
$K$/$N$/$N_b$ & $8$/$8$/$4$ & $L_r$/BS--road dist. & $500$/$15$~m\\
$v_{\min}$/$v_{\max}$ & $15$/$20$~m/s & $\sigma_a$ & $0.75$~m/s$^2$\\
$f_c$/$B$ & $26$~GHz/$200$~MHz & $p^{\mathrm{tot}}_{\max}$ & $18$~W\\
$\eta_{\mathrm{PA}}$/$p_0$ & $0.35$/$2$~W & $p_{\mathrm{RF}}$/$p_{\mathrm{PS}}$ & $0.25$/$0.02$~W\\
$\sigma_{\mathrm{RCS}}$/$G_p$ & $11.25$~dBsm/$60$~dB& $T_{\mathrm{cpi}}$/$\gamma_{\mathrm{th}}$ & $10$~ms/$10$~dB\\
$\eta_{\mathrm{opp}}$/$\varrho_{\mathrm{SI}}$/$\chi_c$ & $-10$/$130$/$0$~dB & $n_F$/$L_s$/$\varpi$ & $7$~dB/$6$~dB/$2.2$\\
$L$/$M$/$\epsilon$ & $256$~bits/$256$/$10^{-5}$ & $q_b$/$q_r$/$\kappa_b$ & $0.01$/$0.20$/$-20$~dB\\
$q_{\mathrm{on}}$/$q_{\mathrm{off}}$ & $0.02$/$0.20$ & $\zeta_{\mathrm{on}}$/$\zeta_{\mathrm{off}}$ & $0.35$/$0.01$\\
$T$/$\Delta t$ & $100$/$0.1$~s & $d_{\min}$/$T_d$ & $10$~m/$5$ slots\\
$\underline{\boldsymbol\sigma}$ & \multicolumn{3}{@{}l}{$0.1$~m/$0.1^\circ$/$0.05$~m/s}\\
\midrule
\multicolumn{4}{@{}l}{\textbf{Constraints and objective}}\\
$A_{\max}$/$\rho_{\max}$ & $8$ slots/$5$~m & $D$/$\varepsilon_{\max}$/$D_{\mathrm{em}}$ & $5$ slots/$0.01$/$2$ slots\\
$\alpha$/$\eta_{\mathrm{red}}$ & $0.75$/$0.1$ & $w_A$/$\bar c^{\mathrm{red}}$ & $0.25$/$0.05$\\
\midrule
\multicolumn{4}{@{}l}{\textbf{Learning}}\\
$h_t$/$z_t$ size & $512$/$64\times8$ & MLP/cost-head units & $64$/$256$\\
$H$/replay ratio/$\beta_c$ & $5$/$256$/$5$ & $\varepsilon_{\mathrm{tr}}$/$W$/$C_0$ & $1$/$300$/$100$\\
$w_{\mathrm{phy}}$/$w_{\mathrm{rol}}$/$w_f$ & $1$/$1$/$20$ & $\lambda_j$ init./$\lambda_{\max}$/$\eta_\lambda$ & $0.1$/$100$/$10^{-3}$\\
$\omega$ init./$\omega_{\max}$/$\kappa_\omega$ & $2$/$4$/$0.995$ & $\kappa_{\mathrm{NIS}}$/$\iota_{\max}$ & $0.9$/$3$\\
Envs/training seeds & $4$/$5$ & & \\
\bottomrule
\end{tabular}}
\end{table}

\subsection{Action Shielding and Training Procedure}\label{sec:guards}
Since a learned policy cannot guarantee the per-slot RF-chain and power constraints, especially early in training, the BS maps the action of the actor to an executed action before transmission, using only information available at the BS. First, communication requests for vehicles without transmittable packets are dropped, the requested communication beams are reassigned to the backlogged vehicles in earliest-deadline-first order, and a packet whose remaining slack reaches the emergency margin $D_{\mathrm{em}}$ receives an additional beam if fewer than $N_b$ beams are active. Second, the sensing-only beams are redirected to the vehicles with the largest observable tracking risk. Third, at most $N_b$ beams are kept, sensing-only beams are removed and apertures are reduced until $p^{\mathrm{circ}}_t\le p^{\mathrm{tot}}_{\max}$, and the radiated powers are scaled such that $\sum_{i\in\Mset_t}p_{i,t}\le\eta_{\mathrm{PA}}(p^{\mathrm{tot}}_{\max}-p^{\mathrm{circ}}_t)$, which, by \eqref{eq:totpower}, guarantees \eqref{eq:c_hw} and \eqref{eq:c_pow} in every slot. The shield is applied only to the executed actions, not to the imagined ones, which are sampled from the actor, and it forces no sensing beam for the AoI, so that AoI violations remain visible in $\mathcal Y_{i,t}$. 

Algorithm~\ref{alg:lwm} summarizes the training. All networks are updated by a single optimizer on the sum of their losses, where the imagined trajectories are detached so that the actor and critic losses do not update the world model, and the critics are regularized toward target copies, as in DreamerV3~\cite{hafner2025dreamerv3}.

\begin{figure}[t!]
    \centering
    \includegraphics[width=\columnwidth]{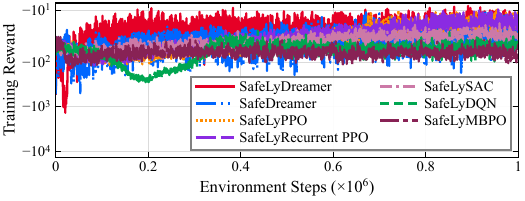}
    \vspace{-17 pt}
    \caption{Training reward versus environment steps.}
    \label{fig:train}
\end{figure}
\begin{figure}[t!]
    \centering
    \includegraphics[width=\columnwidth]{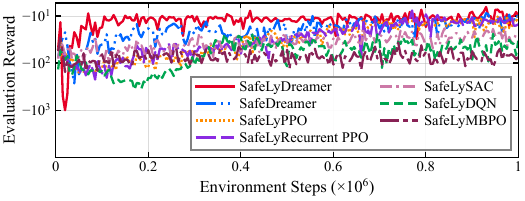}
    \vspace{-17 pt}
    \caption{Evaluation reward versus environment steps.}
    \label{fig:eval}
\end{figure}

\section{Simulation Results} \label{Results}
We evaluate \method{} in terms of the objective of (P1) and the joint constraint violation rate, with the parameters in Table~\ref{tab:system}. Its other hyperparameters follow the default settings of DreamerV3~\cite{hafner2025dreamerv3}. The slot duration $\Delta t$ equals the message period of sensor information sharing~\cite{3gpp22186}. Vehicles keep their lanes, i.e., $\mathcal V=\{[v,0]^\top \!\!: v_{\min}\le v\le v_{\max}\}$ in \eqref{eq:mobility}, and are initially placed with a minimum separation $d_{\min}$. The traffic parameters give a stationary mean arrival rate of $\bar\zeta=0.041$ packets per slot, and arrivals are suppressed in the last $T_d$ slots of each episode so that the queues can drain. Following the $99\%$ reliability of this service, we set $\varepsilon_{\max}=1\%$, and the deadline $D=5$ slots equals the mean blockage duration $1/q_r$.

We compare \method{} with three types of baselines, all of which use the same action shield as \method{}. (i) SafeDreamer~\cite{huang2024safedreamer} shares the RSSM, reward, and calibrated tracking cost of \method{}. However, it enforces each constraint through a learned multiplier, which is driven by the worst-vehicle average AoI and the worst-vehicle failure fraction for the AoI and reliability constraints, respectively. (ii) The DRL baselines comprise the model-free proximal policy optimization (PPO), recurrent PPO, soft actor--critic (SAC), and deep Q-network (DQN), and the model-based policy optimization (MBPO). They are denoted by the prefix SafeLy because they use the same virtual queue costs as \method{}. (iii) The non-learning baselines are a drift-plus-penalty mixed-integer linear program (DPP-MILP), a round-robin (RR) scheduler, and a priority-based scheduler. DPP-MILP applies the drift-plus-penalty method~\cite{neely2010stochastic, ataeebojd2026resource} to (P1) and jointly optimizes the beam modes, apertures, and powers in every slot. The RR scheduler selects the next two vehicles in cyclic order in every slot, whereas the priority-based scheduler selects up to four vehicles with the highest priority, computed from the observed AoI, tracking, and delivery deficits. Both schedulers use the full aperture and allocate the power by water-filling. The learning-based methods use $5$ training seeds, whereas the non-learning ones are averaged over $100$ random snapshots of $T$ slots each.

\subsection{Training Performance}
Fig.~\ref{fig:train} shows the training reward versus the number of environment steps. \method{} attains the highest training reward within $1.5\times10^5$ steps and maintains it thereafter. In contrast, SafeDreamer improves more slowly and repeatedly drops below $-10^2$, consistent with its multipliers responding only after the costs exceed their thresholds. The SafeLy baselines converge either more slowly or to a lower reward, which is attributed to the absence of a latent world model of the partially observed network. In particular, SafeLyPPO and SafeLyRecurrent PPO require about $6\times10^5$ steps to attain a reward comparable to that of \method{}, demonstrating the higher sample efficiency of \method{}. Since all methods use the same action shield, these differences stem from learning rather than from the shield.

\begin{figure*}[t!]
    \centering
    \includegraphics[width=\textwidth]{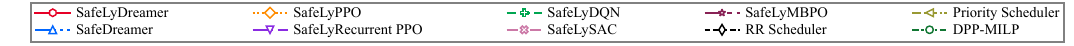}\\
    \subfloat[]{\includegraphics[width=0.33\textwidth]{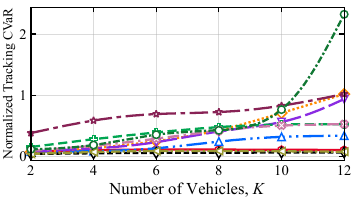}\label{fig:scale_cvar}}\hfill
    \subfloat[]{\includegraphics[width=0.33\textwidth]{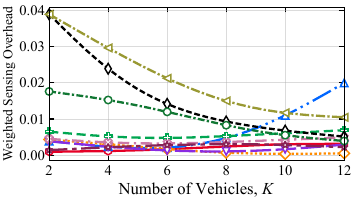}\label{fig:scale_sens}}\hfill
    \subfloat[]{\includegraphics[width=0.33\textwidth]{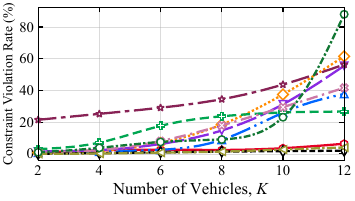}\label{fig:scale_vio}} \vspace{-4 pt}
    \caption{Scalability with the number of vehicles $K$: (a) normalized tracking CVaR, (b) weighted sensing overhead, and (c) joint constraint violation rate. \vspace{-4 pt}}
    \label{fig:scale}
\end{figure*}

\begin{figure*}[t!]
    \centering
    \subfloat[]{\includegraphics[width=0.33\textwidth]{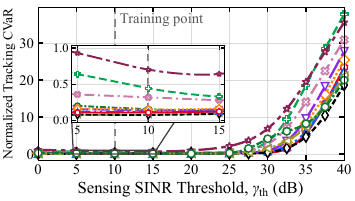}\label{fig:sinr_cvar}}\hfill
    \subfloat[]{\includegraphics[width=0.33\textwidth]{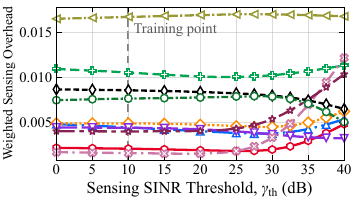}\label{fig:sinr_sens}}\hfill
    \subfloat[]{\includegraphics[width=0.33\textwidth]{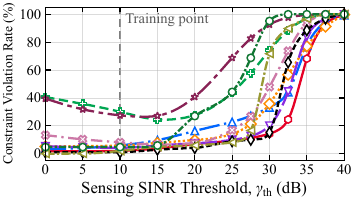}\label{fig:sinr_violation}} 
    \caption{Robustness to the sensing SINR detection threshold: (a) normalized tracking CVaR, (b) weighted sensing overhead, and (c) joint constraint violation rate. \vspace{-6 pt}}
    \label{fig:sensing_sinr}
\end{figure*}

\begin{figure*}[t!]
    \centering
    \includegraphics[width=\textwidth]{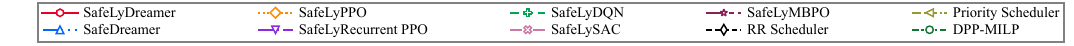}\\
    \subfloat[]{\includegraphics[width=0.33\textwidth]{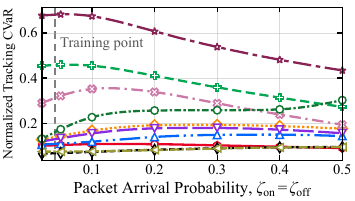}\label{fig:rob_arrival_cvar}}\hfill
    \subfloat[]{\includegraphics[width=0.33\textwidth]{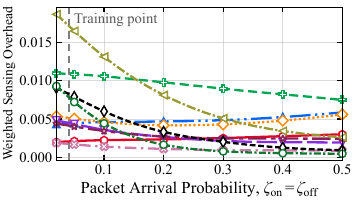}\label{fig:rob_arrival_sens}}\hfill
    \subfloat[]{\includegraphics[width=0.33\textwidth]{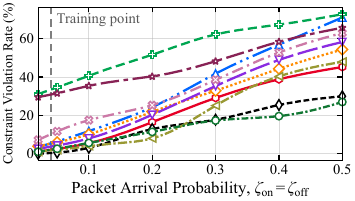}\label{fig:rob_arrival_vio}} \vspace{-4 pt}
    \caption{Robustness to unseen traffic loads: (a) normalized tracking CVaR, (b) weighted sensing overhead, and (c) joint constraint violation rate. \vspace{0 pt}}
    \label{fig:rob_arrival}
\end{figure*}

\subsection{Evaluation Performance}
To evaluate the policies, we run them every $5{,}000$ environment steps on $3$ evaluation episodes, each in a separate environment and without exploration noise. Similar to Fig.~\ref{fig:train}, Fig.~\ref{fig:eval} shows that \method{} reaches the highest evaluation reward, about $-12$, within about $1.5\times10^5$ steps and maintains it. However, SafeDreamer approaches this level only after about $6\times10^5$ steps, and SafeLyPPO and SafeLyRecurrent PPO only after about $7\times10^5$ steps, whereas the evaluation rewards of the other SafeLy baselines remain lower. Moreover, over the last $10^5$ steps, \method{} violates the constraints in only $1.6\%$ of the evaluation episodes, against $8.3\%$ for SafeDreamer.

Fig.~\ref{fig:scale} shows the two terms of the objective of (P1) and the joint constraint violation rate versus the number of vehicles $K$. In Fig.~\ref{fig:scale_cvar}, the tracking CVaR of \method{} remains between $0.09$ and $0.13$, whereas SafeDreamer stays comparably low up to $K=6$ but reaches $0.34$ at $K=12$. Although both schemes build on the same type of world model, the multipliers of SafeDreamer react only after the worst-vehicle costs exceed their thresholds and cannot identify the lagging vehicles as $K$ grows. In contrast, \method{} propagates the per-vehicle AoI and reliability debt through imagination, which steers the actor toward lagging vehicles before their constraints are violated. As $K$ grows, beams and sensing opportunities are shared among more vehicles, and the model-free baselines must learn which vehicles to serve from real interaction over state and action spaces that grow with $K$, which increases their tracking CVaR. SafeLyMBPO has the highest tracking CVaR among the learning-based methods, since its model cannot infer the hidden blockage and traffic states. The RR and priority-based schedulers follow fixed scheduling rules that serve every vehicle frequently. The BS thus receives echo signals from each vehicle more often, which reduces the tracking error and yields a lower tracking CVaR than that of \method{}. However, this gain stems from more sensing actions. As shown in Fig.~\ref{fig:scale_sens}, both schedulers incur a higher weighted sensing overhead than \method{} for every $K$, and they also consume more power. At $K=8$, \method{} needs up to $90\%$ less sensing overhead and up to $56\%$ less power than the non-learning baselines.

Fig.~\ref{fig:scale_vio} shows the joint constraint violation rate, i.e., the fraction of evaluation episodes in which at least one constraint of (P1) is violated. The violation rate of \method{} reaches only about $6\%$ at $K=12$, compared with $38\%$ for SafeDreamer and up to $61\%$ for the SafeLy baselines. DPP-MILP performs worse than \method{} and the other non-learning baselines, since it relies on the Lyapunov drift-plus-penalty method, which optimizes the decisions slot by slot without anticipating future slots, and its alternating optimization converges only to a suboptimal solution.


\subsection{Test Performance}
To check the robustness to unseen network conditions, we test the trained policies on $250$ episodes. We first vary the detection threshold $\gamma_{\mathrm{th}}$, which was $10$~dB during training, in Fig.~\ref{fig:sensing_sinr}. A higher threshold refreshes the tracks less often, so the vehicles that are no longer detected dominate the CVaR in~\eqref{eq:cvar}. Up to about $25$~dB, the tracking CVaR of all methods except SafeLyMBPO remains below one, as shown in Fig.~\ref{fig:sinr_cvar}, but the non-learning baselines need a higher sensing overhead than \method{} at every threshold, as shown in Fig.~\ref{fig:sinr_sens}. In Fig.~\ref{fig:sinr_violation}, \method{} still violates the constraints in only about $14\%$ of the episodes at $30$~dB, whereas SafeDreamer reaches about $33\%$. This is mainly because only $0.09\%$ of the packets of \method{} are late or dropped, compared with $2.49\%$ for SafeDreamer. Beyond $30$~dB, the echoes of distant vehicles, which decay with $r_{i,t}^{4}$ in~\eqref{eq:echo}, rarely reach the threshold, and all policies reach about $100\%$ violations at $40$~dB. Still, at $32.5$~dB, \method{} has only $22\%$ violations, against $69\%$ for RR and $90\%$ for the priority-based scheduler. 

We also vary the packet arrival probability $\zeta=\zeta_{\mathrm{on}}=\zeta_{\mathrm{off}}$ per vehicle and slot, which was about $0.04$ during training. In Fig.~\ref{fig:rob_arrival_cvar}, the tracking CVaR of \method{} stays at about $0.1$ at every load, because more communication beams provide more opportunistic echoes. SafeDreamer increases to about $0.15$, and the SafeLy baselines and DPP-MILP are higher. The RR and priority-based schedulers attain a lower tracking CVaR at light load, at the cost of a higher sensing overhead in Fig.~\ref{fig:rob_arrival_sens}. At heavy load, their sensing overhead drops, since the communication echoes already refresh the tracks, and their tracking CVaR rises to that of \method{}. The sensing overhead of \method{} rises slightly with the load, since it is tested at loads that it did not see during training. In Fig.~\ref{fig:rob_arrival_vio}, all violation rates grow with the load, as more packets compete for the same beams. Even without retraining, \method{} is the safest learned policy at every load, with $45\%$ violations at $\zeta=0.5$, against $71\%$ for SafeDreamer, as fewer of its packets are late or dropped. In Table~\ref{tab:cost}, the non-learning baselines need up to $6.4$ times the sensing actions and $7.5$~W more power than \method{} for $\gamma_{\mathrm{th}}\ge25$~dB, and DPP-MILP exceeds the $100$~ms slot for $\zeta\ge0.3$.

\begin{table}[t!]
\caption{Test Performance, Memory, and Computation Time of \method{}, SafeDreamer, and the Non-Learning Baselines}
\label{tab:cost}
\centering
\scriptsize
\setlength{\aboverulesep}{1pt}
\setlength{\belowrulesep}{2pt}
\setlength{\tabcolsep}{1.3pt}
\begin{tabular}{@{}lcccccccc@{}}
\toprule
Method & Sensing & $p^{\mathrm{tot}}_t$ & Failed & Violation & Memory & \multicolumn{3}{c}{Comput. time (ms)}\\
\cmidrule(l){7-9}
 & actions & (W) & pkts. (\%) & rate (\%) & (MB) & Enc. & RSSM & Policy\\
\midrule
\multicolumn{9}{@{}l}{\bfseries\boldmath $\gamma_{\mathrm{th}}=25~\mathrm{dB}$}\\
\method{}           & $0.26$ & $8.28$ & $0.09$ & $9.4$ & $2.21$ & $1.1$ & $1.6$ & $0.9$\\
SafeDreamer         & $0.47$ & $9.47$ & $1.75$ & $22.6$ & $2.21$ & $1.1$ & $1.4$ & $0.9$\\
RR scheduler        & $0.89$ & $10.84$ & $0.02$ & $9.0$ & $<0.01$ & -- & -- & $0.13$\\
Priority scheduler  & $1.63$ & $12.41$ & $0.00$ & $8.0$ & $<0.01$ & -- & -- & $0.28$\\
DPP-MILP            & $0.80$ & $15.82$ & $1.99$ & $42.0$ & $0.61$ & -- & -- & $61.5$\\
\cmidrule(lr){1-9}
\multicolumn{9}{@{}l}{\bfseries\boldmath $\gamma_{\mathrm{th}}=30~\mathrm{dB}$}\\
\method{}           & $0.26$ & $8.24$ & $0.09$ & $14.2$ & $2.21$ & $1.1$ & $1.6$ & $0.9$\\
SafeDreamer         & $0.47$ & $9.39$ & $2.49$ & $33.2$ & $2.21$ & $1.1$ & $1.4$ & $0.9$\\
RR scheduler        & $0.90$ & $11.10$ & $0.02$ & $11.0$ & $<0.01$ & -- & -- & $0.13$\\
Priority scheduler  & $1.68$ & $12.89$ & $0.17$ & $76.0$ & $<0.01$ & -- & -- & $0.28$\\
DPP-MILP            & $0.91$ & $15.66$ & $5.64$ & $100.0$ & $0.62$ & -- & -- & $66.5$\\
\cmidrule(lr){1-9}
\multicolumn{9}{@{}l}{\bfseries\boldmath $\gamma_{\mathrm{th}}=35~\mathrm{dB}$}\\
\method{}           & $0.38$ & $8.64$ & $0.65$ & $70.2$ & $2.21$ & $1.1$ & $1.6$ & $0.9$\\
SafeDreamer         & $0.54$ & $9.32$ & $4.96$ & $79.2$ & $2.21$ & $1.1$ & $1.4$ & $0.9$\\
RR scheduler        & $0.92$ & $11.45$ & $0.45$ & $89.0$ & $<0.01$ & -- & -- & $0.13$\\
Priority scheduler  & $1.81$ & $14.04$ & $0.92$ & $97.0$ & $<0.01$ & -- & -- & $0.29$\\
DPP-MILP            & $0.96$ & $15.79$ & $6.87$ & $100.0$ & $0.68$ & -- & -- & $68.9$\\
\cmidrule(lr){1-9}
\multicolumn{9}{@{}l}{\bfseries\boldmath $\zeta=0.1$}\\
\method{}           & $0.26$ & $11.54$ & $0.08$ & $4.8$ & $2.21$ & $1.1$ & $1.6$ & $0.9$\\
SafeDreamer         & $0.48$ & $12.16$ & $0.46$ & $11.9$ & $2.21$ & $1.1$ & $1.4$ & $0.9$\\
RR scheduler        & $0.61$ & $12.27$ & $0.03$ & $2.0$ & $<0.01$ & -- & -- & $0.13$\\
Priority scheduler  & $1.25$ & $13.41$ & $0.07$ & $5.0$ & $<0.01$ & -- & -- & $0.23$\\
DPP-MILP            & $0.45$ & $16.33$ & $0.03$ & $6.0$ & $0.59$ & -- & -- & $61.3$\\
\cmidrule(lr){1-9}
\multicolumn{9}{@{}l}{\bfseries\boldmath $\zeta=0.3$}\\
\method{}           & $0.25$ & $16.21$ & $0.26$ & $29.4$ & $2.21$ & $1.1$ & $1.6$ & $0.9$\\
SafeDreamer         & $0.46$ & $15.59$ & $0.78$ & $42.4$ & $2.21$ & $1.1$ & $1.4$ & $0.9$\\
RR scheduler        & $0.22$ & $15.32$ & $0.12$ & $17.0$ & $<0.01$ & -- & -- & $0.14$\\
Priority scheduler  & $0.51$ & $16.31$ & $0.27$ & $26.0$ & $<0.01$ & -- & -- & $0.24$\\
DPP-MILP            & $0.14$ & $16.74$ & $0.06$ & $18.0$ & $0.60$ & -- & -- & $125.3$\\
\cmidrule(lr){1-9}
\multicolumn{9}{@{}l}{\bfseries\boldmath $\zeta=0.5$}\\
\method{}           & $0.28$ & $17.02$ & $0.38$ & $45.3$ & $2.21$ & $1.1$ & $1.6$ & $0.9$\\
SafeDreamer         & $0.55$ & $16.21$ & $1.25$ & $71.1$ & $2.21$ & $1.1$ & $1.4$ & $0.9$\\
RR scheduler        & $0.11$ & $16.49$ & $0.23$ & $30.0$ & $<0.01$ & -- & -- & $0.15$\\
Priority scheduler  & $0.28$ & $17.36$ & $0.48$ & $48.0$ & $<0.01$ & -- & -- & $0.25$\\
DPP-MILP            & $0.11$ & $16.92$ & $0.10$ & $27.0$ & $0.69$ & -- & -- & $196.3$\\
\bottomrule
\end{tabular}
\end{table}

\section{Conclusion} \label{Conclusion}
This paper studied sensing-assisted vehicular communication under random traffic, where the same beams track the vehicles and deliver their packets, so that the delay reliability of each vehicle depends on its tracking accuracy. We formulated the joint scheduling and resource allocation problem as a constrained POMDP and proposed \method{}, which combines world models and Lyapunov optimization by making the constraint debt of each vehicle part of the imagined state. We showed that, for any policy, stable AoI queues imply the sensing AoI constraints and the reliability queues bound the excess of the failure fraction of each vehicle over its target within every episode. \method{} converged faster than SafeDreamer and had far fewer violations under unseen conditions. Compared with the non-learning baselines, it attained a similar safety level at light traffic with much less sensing overhead and power and was more robust to high detection thresholds.

\balance

\bibliographystyle{IEEEtran}
\bibliography{References}

\end{document}